\documentclass[10pt,twocolumn,letterpaper]{article}
\usepackage[pagenumbers]{cvpr}
\PassOptionsToPackage{no-math}{fontspec}
\usepackage{fontspec}
\usepackage{microtype}
\newcommand{\delrope}{\ensuremath{\Delta}\text{-RoPE}}

\definecolor{cvprblue}{rgb}{0.21,0.49,0.74}
\usepackage[breaklinks,colorlinks,allcolors=cvprblue]{hyperref}
\hypersetup{pdftitle={Relation-Mediated Attention for Cross-Modal Information Transfer},
pdfauthor={Baolong Gao, Yuhan Dong, Fuchun Sun, Yikai Wang}}
\newenvironment{appendixtable}
  {\par\addvspace{7pt}\noindent\begin{minipage}{\linewidth}\captionsetup{type=table}}
  {\end{minipage}\par\addvspace{8pt}}
\newenvironment{appendixfigure}
  {\par\addvspace{10pt}\noindent\begin{minipage}{\linewidth}\captionsetup{type=figure}}
  {\end{minipage}\par\addvspace{10pt}}

\makeatletter
\patchcmd{\@maketitle}{\vskip .375in}{\vskip 9pt}{}{}
\patchcmd{\@maketitle}{\vspace*{24pt}}{\vspace*{10pt}}{}{}
\patchcmd{\@maketitle}{\vspace*{12pt}}{\vspace*{2pt}}{}{}
\makeatother
\begin{document}
\title{Relation-Mediated Attention for Cross-Modal Information Transfer}
\author{Baolong Gao\textsuperscript{1}\qquad
Yuhan Dong\textsuperscript{1}\qquad
Fuchun Sun\textsuperscript{2}\qquad
Yikai Wang\textsuperscript{3,*}\\[4pt]
{\normalsize \textsuperscript{1}Shenzhen International Graduate School, Tsinghua University}\\[1pt]
{\normalsize \textsuperscript{2}Department of Computer Science and Technology, Tsinghua University\qquad
\textsuperscript{3}Beijing Normal University}\\[3pt]
{\small \textsuperscript{*}Corresponding author:
\href{mailto:yikaiw@bnu.edu.cn}{\nolinkurl{yikaiw@bnu.edu.cn}}}}
\maketitle

\begin{abstract}
Multimodal models commonly use cross attention to transfer information
from one modality to another. However, as noted in prior work, standard
cross attention matches and aggregates tokens, leaving relational
information implicit in the transferred content. We introduce
\textbf{Relation-Mediated Attention (RMA)}, an extensible three-stage
framework for cross-modal information transfer that supports constructing
and composing relation computations alongside native cross attention.
It constructs relation tokens within modalities, uses them for cross-modal
interaction, and integrates the resulting readouts into native cross
attention outputs or existing relation tokens. Within this framework,
we construct relations across time to use dynamic cues from real-world
signals. We introduce
\textbf{\boldmath\delrope{}} to organize these relations and their
cross-modal use by encoding each relation's time span and position on a
shared physical timeline. Across five multimodal models, RMA with
\delrope{} improves performance in robotic manipulation and multimodal
generation, with results such as FastWAM's 99.05\% success on LIBERO
(+0.70~pp). Ablations examine RMA's construction and interaction choices.
For example, adding the same cross-modal relation update in ME-Dex
improves RoboTwin Random success for one RMA construction (+8.34~pp)
but reduces it for another ($-4.28$~pp), compared with each configuration
without the update. These results support constructing and composing
relation tokens as an effective way to extend cross attention.
Project page: \url{https://gaobl1024.github.io/RMA/}.
\end{abstract}

\section{Introduction}
\label{sec:intro}

\begin{figure*}[t]
\centering
\includegraphics[width=\linewidth]{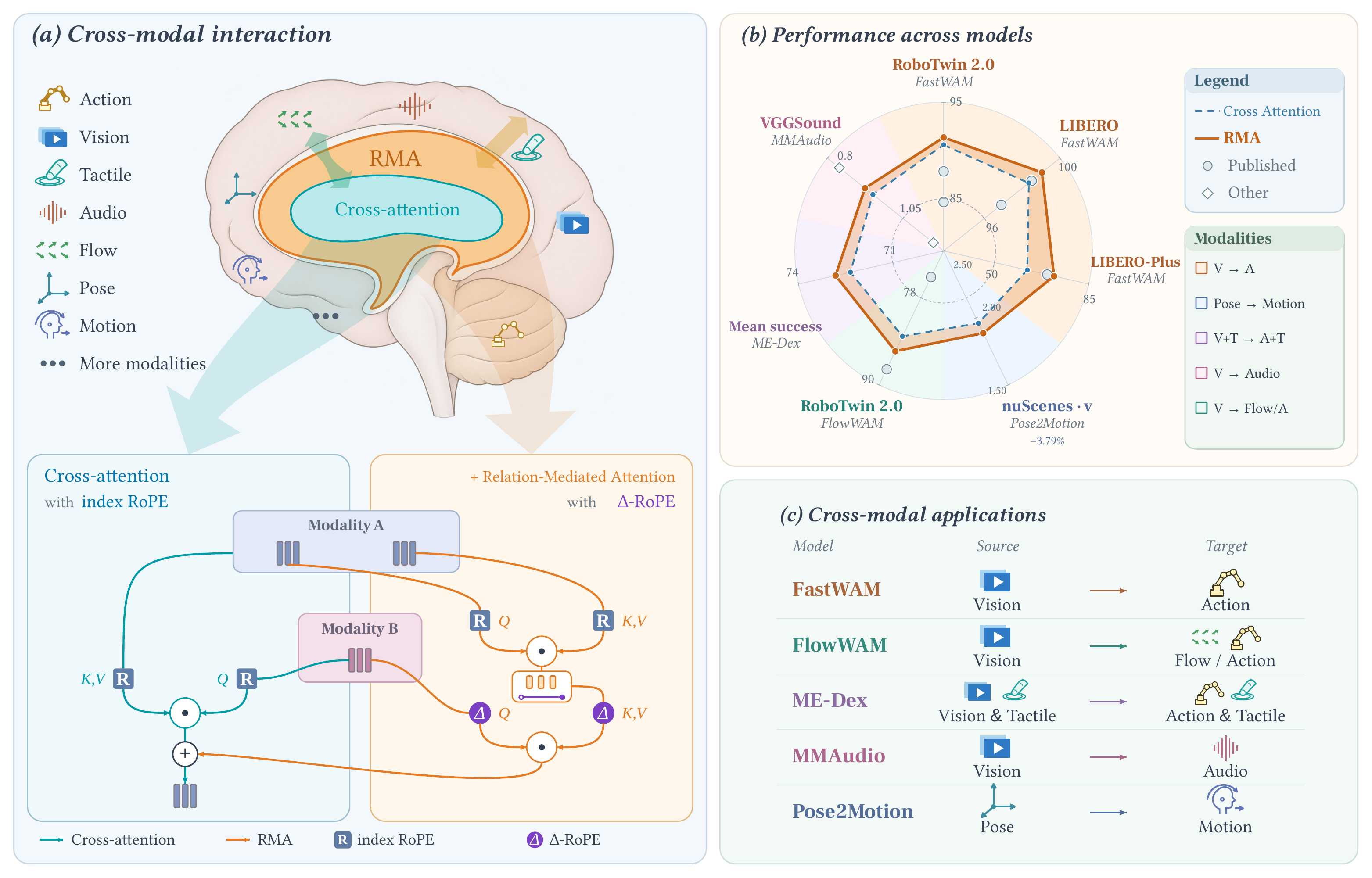}
\caption{\textbf{Relation-mediated information transfer across multimodal models.}
(a) RMA constructs relations within modalities for cross-modal readout
alongside native cross attention. \delrope{} organizes matching by physical
time. (b) Results from Table~\ref{tab:main}, with ME-Dex averaged over Clean
and Random, plus contextual markers for published results and different
protocols (Supplementary Sec.~\ref{app:figure_context}). Comparisons use individual axes, with
axis-specific scales, piecewise for success and FD-VGG, placing better
performance outward. (c) Applications across expert-based, unified, and
joint-attention models, together with real-signal motion estimation.}
\label{fig:overview}
\end{figure*}

A central goal of multimodal learning is to make information from one
modality useful to another~\cite{nagrani2021mbt,li2023blip2}.
Cross attention provides a common interface for this transfer: a receiving
modality queries and aggregates features from another
modality~\cite{vaswani2017attention,lu2019vilbert}.
The demands on this interface vary across applications. Examples include
using a pretrained video model's intermediate representations for action
learning~\cite{yuan2026fastwam}, integrating low-dimensional, high-rate
physical feedback such as touch with visual context for
control~\cite{zhang2026medex,niu2026trex}, and maintaining temporal
correspondence between video and audio~\cite{cheng2025mmaudio}.
Real-world observations may also arrive asynchronously and at different
sampling rates, complicating their use by the receiving
modality~\cite{tsai2019mult}.
These diverse requirements raise a common question: how can cross-modal
computation be organized to transfer information more effectively?

Standard cross attention transfers relational information by aggregating
source features~\cite{altabaa2024abstractors,altabaa2024dat}.
Prior work shows that redesigning communication paths and enriching
feature interactions can improve cross-modal information
transfer~\cite{nagrani2021mbt,pan2020xlinear}.
Research on relational processing further shows the value of explicitly
representing relations and using them in subsequent
computation~\cite{altabaa2024abstractors,altabaa2024dat}.
Together, these findings motivate a framework for jointly designing how
relations are constructed within modalities and how they participate in
subsequent cross-modal computation.

We propose \textbf{Relation-Mediated Attention (RMA)}, an extensible
three-stage framework that extends cross attention for cross-modal
information transfer (Fig.~\ref{fig:overview}). First, participating
modalities can construct relation tokens by applying attention between
groups of their own tokens. Then, a receiving modality queries these
relation tokens using its native or relation tokens. Finally, an integration
operator combines the readout with the receiving modality's native attention
output or relation tokens. Updated relation tokens can then participate in
subsequent cross-modal interactions.

To apply RMA to real-world dynamic signals, we adopt a modeling hypothesis
that we call the \textbf{Multimodal World-State Order Hypothesis}.
Here, order refers to temporal derivative order, with position and
velocity illustrating zeroth- and first-order states,
respectively~\cite{friston2010generalised,dacosta2024generalised}.
Changes in position over time can provide cues for estimating velocity.
Under this hypothesis, similar links may exist across modalities.
Temporal changes in lower-order states observed by a source modality may
provide higher-order dynamic cues needed by a receiving modality.
This motivates us to construct relations across time within RMA and
introduce \textbf{\boldmath\delrope{}} to organize their cross-modal use
by physical time. It encodes each relation's time span and position on a
shared physical timeline, allowing receiving queries to match relations
using both content and temporal relationships.

Experiments across five models with different modality combinations and
architectures show that RMA with \delrope{} improves performance over
cross attention baselines in robotic manipulation, multimodal generation,
and motion estimation. For example, FastWAM with RMA and \delrope{}
achieves 99.05\% success on LIBERO (+0.70~pp), 72.13\% on LIBERO-Plus
(+9.92~pp), and 91.35\% on RoboTwin 2.0 (+0.77~pp).
In ME-Dex, a vision--tactile--action Mixture-of-Transformers (MoT) model,
adding the same relation update changes Random success by +8.34 or
$-4.28$~pp depending on RMA's construction. An effective combination of
construction and interaction outperforms native cross attention on Clean
(+0.26~pp) and Random (+0.68~pp).
These findings support the joint design of relation construction and
cross-modal interaction within RMA for more effective information transfer.

Our contributions are:
\begin{itemize}
\item \textbf{Relation-Mediated Attention (RMA).}
We propose an extensible three-stage framework for cross-modal information
transfer that supports constructing and composing relation computations
alongside native cross attention.
\item \textbf{\boldmath\delrope{}.}
For cross-modal information transfer in real-world dynamic signals, we
introduce \delrope{} to organize RMA by physical time.
\item \textbf{Empirical evaluation and design findings.}
We demonstrate the effectiveness of RMA with \delrope{} across diverse
modality combinations and architectures. Guided by the Multimodal
World-State Order Hypothesis, we use ablations to study RMA's construction
and composition, showing how explicit relation computation can exploit
dynamic cues to improve cross-modal information transfer.
\end{itemize}

\section{Related Work}
\label{sec:related}

\paragraph{Attention architectures and relational computation.}
Attention architectures vary in the features they exchange and the
operations used to exchange them. MCAN combines within-modality attention
with question-guided attention over image features, while MBT routes
cross-modal exchange through a small set of shared bottleneck
tokens~\cite{yu2019mcan,nagrani2021mbt}.
Perceiver IO maps inputs to a latent array, processes that array, and
uses output queries to retrieve task-specific information. These
queries can specify positions, tasks, or modalities, allowing the same
processed latents to support different output
structures~\cite{jaegle2022perceiverio}.
X-Linear attention uses bilinear interactions to weight spatial features
and channels, while Compositional Attention lets each search select from
multiple retrieval functions~\cite{pan2020xlinear,mittal2021compositional}.
DCMHA composes attention heads, and Edge Transformers update pairwise
representations through triangular
attention~\cite{xiao2024dcmha,rma_rel_2112_00578}.
Abstractors weight symbols by learned relations to form abstract
representations, while DAT separates sensory and relational attention
within a Transformer~\cite{altabaa2024abstractors,altabaa2024dat}.
RDM derives relations from object slots and passes the resulting
embeddings to a diffusion model through cross attention, using spatial
relationships to guide image generation~\cite{rma_rel_2610_09780}.
These designs show how intermediate representations support fusion and
conditioning. Transferring constructed relations across modality
combinations also calls for control over which relationships are
represented, how receivers use them, and how the resulting updates enter
the host model. RMA provides an extensible three-stage framework that
lets each model specify relation construction, compose cross-modal
interactions, and integrate relation readouts into native cross attention
or an existing RMA computation. For example, a relation bank can serve
multiple receivers or update another bank before readout.

\paragraph{Dynamic representations and temporal encoding.}
The Temporal Relation Network aggregates relations over ordered
frame tuples at multiple scales for video recognition~\cite{zhou2018trn}.
Temporal-Relational CrossTransformers match ordered frame tuples
across query and support videos for few-shot action recognition. Each
query tuple can draw on different support subsequences, accommodating
variations in action speed and temporal offset~\cite{perrett2021trx}.
DeltaWAM encodes changes between consecutive visual feature maps as
delta tokens and conditions the action branch on predicted transitions
alongside current visual features, illustrating how explicit change
representations can strengthen visual-to-action
transfer~\cite{jiang2026deltawam}.
InternW0-$\Delta$ and 4D-WAM pursue related goals through latent-difference
supervision and temporal feature
alignment~\cite{miao2026internw0delta,yang2026fourDwam}.
Time2Vec encodes observation times, and mTAN uses learned time
embeddings to aggregate irregularly sampled observations at query
times~\cite{kazemi2019time2vec,shukla2021mtan}.
TIE integrates rotary position features over supplied event intervals
to condition video generation~\cite{shu2026tie}.
When relations are constructed from pairs of observations, the time
span available for matching depends on how the observations are paired.
For example, changes ending at the same time can cover different
durations. Within RMA, \delrope{} associates each temporal relation
with a signed span and a reference time derived from the paired
observations. This lets point and relation queries match the
constructed relations on a shared physical timeline.

\paragraph{Cross-modal attention in multimodal generative models.}
Multimodal generative models exchange information through attention
between modality-specific branches or within shared backbones.
FastWAM and ME-Dex connect video--action and vision--tactile--action
experts through shared attention,
respectively~\cite{yuan2026fastwam,zhang2026medex}.
MMAudio uses joint attention over visual conditions, text conditions,
and audio latents~\cite{cheng2025mmaudio}, while FlowWAM uses self-attention
over RGB and optical-flow tokens within a shared
backbone~\cite{chen2026flowwam}.
These architectures provide diverse settings for studying how attention
computations can be constructed and extended to improve cross-modal
information transfer.

\section{Method}
\label{sec:method}
\begin{figure*}[t]
\centering
\includegraphics[width=\linewidth]{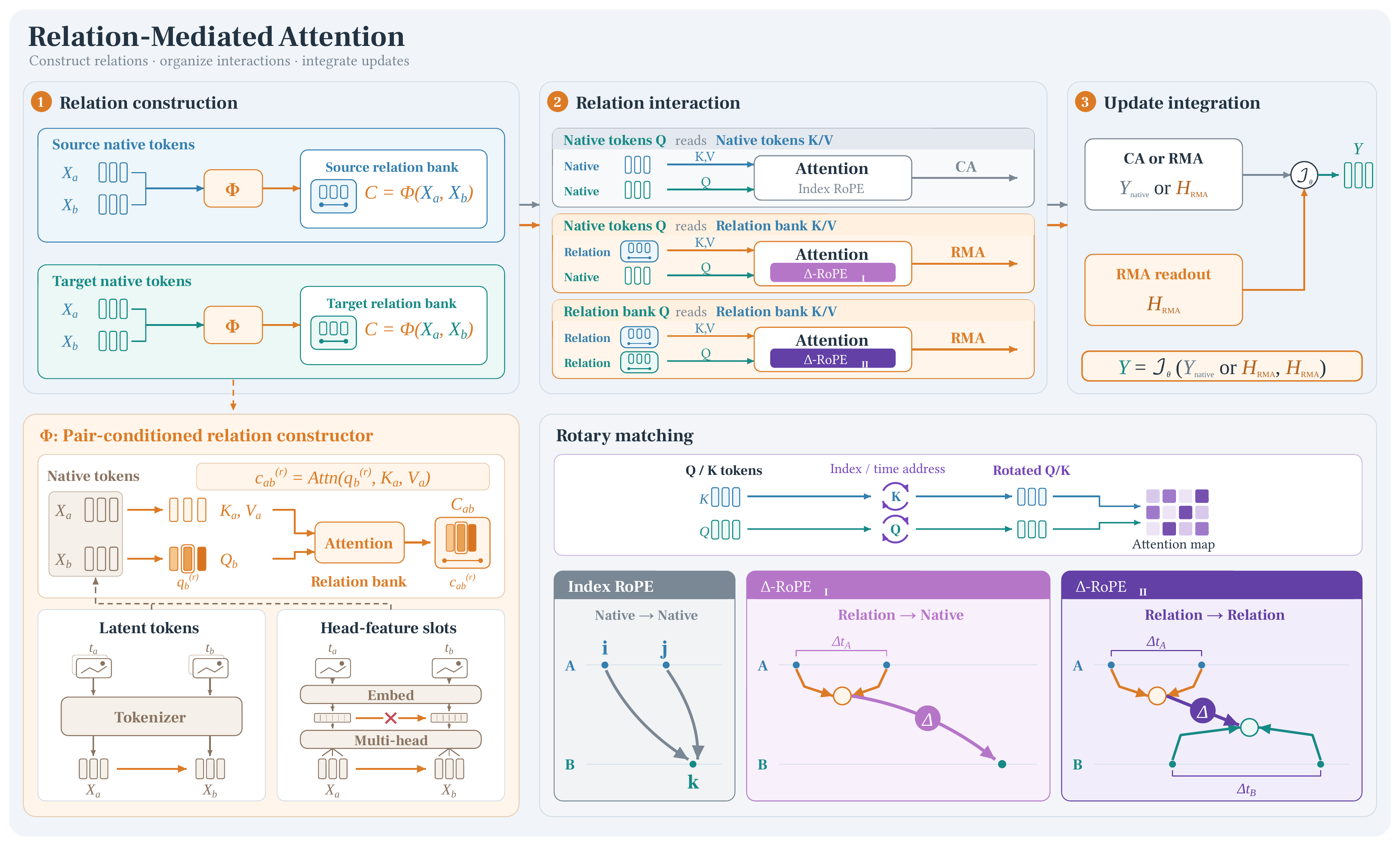}
\caption{\textbf{RMA and physical-time relation matching.}
Stage 1 constructs relations between paired feature groups. Stage 2 lets
native or relation queries read them. Stage 3 integrates the readout with
native cross attention (CA) or a preceding RMA output through
Eq.~\eqref{eq:rma_update}.
The lower left shows spatial-token and head-feature constructions.
The lower right compares index-based reading with \delrope{} for native
queries reading relations (I) and relations reading relations (II), using
spans and query-relative physical time. Arrows in the rotary examples
run from keys/values to queries.}
\label{fig:architecture}
\end{figure*}

We first define RMA's three stages and introduce \delrope{} for temporal
relation matching (Fig.~\ref{fig:architecture}). After specifying token
reference times, we describe how to jointly design relation construction
and token encoding, and compose
cross-modal relation interactions.

\begin{table*}[t]
\centering\small
\setlength{\tabcolsep}{5pt}
\caption{\textbf{Task performance across modality combinations and architectures.}
Ours is RMA with \delrope{}; Native denotes the cross attention baseline,
retaining each model's original attention mechanism and positional
encoding. Success is in percent; bold marks the better value.
Training, evaluation, and comparison protocols are provided in
Supplementary Sec.~\ref{app:protocols}.}
\label{tab:main}
\begin{tabular}{lllrr}
\toprule
Model & Benchmark / condition & Metric & Native & Ours\\
\midrule
FastWAM & LIBERO & Success $\uparrow$ & 98.35 & \textbf{99.05}\\
 & LIBERO-Plus & Success $\uparrow$ & 62.21 & \textbf{72.13}\\
 & RoboTwin 2.0 & Success $\uparrow$ & 90.58 & \textbf{91.35}\\
FlowWAM & RoboTwin 2.0 & Success $\uparrow$ & 83.30 & \textbf{85.35}\\
ME-Dex & RoboTwin Clean & Success $\uparrow$ & 87.88 & \textbf{88.14}\\
 & RoboTwin Random & Success $\uparrow$ & 56.82 & \textbf{57.50}\\
MMAudio & VGGSound & DeSync $\downarrow$ & 0.6306 & \textbf{0.6230}\\
 & & IB-Score $\uparrow$ & 0.25966 & \textbf{0.26005}\\
 & & FD-VGG $\downarrow$ & 0.9507 & \textbf{0.9248}\\
Pose2Motion & nuScenes & Linear RMSE $\downarrow$ & 1.96092 & \textbf{1.88656}\\
\bottomrule
\end{tabular}
\end{table*}

\subsection{Relation-Mediated Attention}
\label{sec:rma}

\paragraph{Stage 1: Relation construction.}
Within a participating modality, we construct relation tokens between
feature groups $X_a$ and $X_b$ by letting $X_b$ attend to $X_a$:
\begin{equation}
C_{ab}=\Phi(X_a,X_b)
      =\operatorname{Attn}(\bar Q_b,\bar K_a,V_a).
\label{eq:relation_construct}
\end{equation}
Queries come from $X_b$, while keys and values come from $X_a$.
Bars denote normalization and positional encoding.
The output aggregates content from $X_a$ according to queries from
$X_b$; each output slot forms a relation token.
Feature groups may comprise spatial tokens or head-feature slots
(Fig.~\ref{fig:architecture}).
We collect outputs from a selected pair set $\mathcal P$ into a
\emph{relation bank},
\[
\mathcal C=\{C_{ab}:(a,b)\in\mathcal P\}.
\]
The same construction can be applied to a receiving modality to form
relation queries.

\paragraph{Stage 2: Relation interaction.}
A receiving modality queries the source relation bank using its native
tokens $Z$ or its own relation tokens $\mathcal C^{\mathrm{target}}$:
\begin{equation}
H_{\mathrm{RMA}}=\Psi(U,\mathcal C),\qquad
U\in\{Z,\mathcal C^{\mathrm{target}}\}.
\label{eq:relation_read}
\end{equation}
Here, $\Psi$ forms queries from $U$ and keys and values from $\mathcal C$.
This separates relation construction within a modality from the
selection and aggregation of these relations by another modality.

\paragraph{Stage 3: Update integration.}
An integration operator combines the current relation readout with an
output from native cross attention or a preceding RMA computation,
\begin{equation}
Y=\mathcal I_\theta\!\left(Y_{\mathrm{native}}\text{ or }H_{\mathrm{RMA}},\;H_{\mathrm{RMA}}\right).
\label{eq:rma_update}
\end{equation}
The arguments denote the existing output and current readout,
respectively. Our additive realization for native cross attention is
\begin{equation}
Y=Y_{\mathrm{native}}+\mathcal G_\theta(H_{\mathrm{RMA}}),
\label{eq:rma_additive}
\end{equation}
where $\mathcal G_\theta$ maps the relation readout to the native
output's shape and applies a learned gate.

\subsection{\delrope{} for Relation Matching}
\label{sec:delta_rope}
For query and key representations with temporal coordinates $(s_Q,e_Q)$
and $(s_K,e_K)$, \delrope{} gives the temporal matching term
\begin{equation}
\widetilde q^\top\widetilde k
=q^\top\!\left[R_s(s_K-s_Q)\oplus R_e(e_K-e_Q)\right]k.
\label{eq:delta_score}
\end{equation}
Here $s$ is a signed temporal span and $e$ a reference time on a shared
physical timeline. The matrices $R_s$ and $R_e$ apply rotary encoding
in separate span and anchor subspaces~\cite{su2024roformer}; $q$ and $k$
are the temporal query and key components, and $\widetilde q$ and
$\widetilde k$ are their rotated counterparts. Matching therefore depends
on relation content, differences in temporal span, and relative timing.

We apply this encoding to RMA in multimodal world models. Stage~1
constructs relation tokens between feature groups at different times.
The reference times used to assign spans and anchors are specified in
Section~\ref{sec:token_times}.
In Stage~2, relation tokens from the receiving modality query those from
the source modality. \delrope{} encodes both sides before attention
matching (Fig.~\ref{fig:architecture}, II); the resulting weights
aggregate unrotated values. Existing spatial encodings are retained
where applicable. The endpoint-based realization used in the motion
study is described in Supplementary Sec.~\ref{app:host_instantiations}.

A receiving query associated with a single time $u$ uses $(s_Q,e_Q)=(0,u)$,
recovering point-to-relation matching as a special case
(Fig.~\ref{fig:architecture}, I).

\subsection{Assigning Token Times}
\label{sec:token_times}
RGB and flow tokens use frame or compressed-group reference times;
tactile tokens use acquisition or prediction times; audio tokens follow
their latent sampling grid; and action tokens use execution times.
These times share an origin and unit and define \delrope{}'s relation
spans and anchors.

In WAMs, this alignment places compressed visual tokens and action
queries on the same control-step timeline. Wan's 3D-VAE processes an
initial frame followed by four new frames per slice. We use each slice's
last newly consumed frame as its reference, giving $(0,16,32)$ for nine
observations sampled every four control steps, directly comparable to
action execution times.

\subsection{Co-design and Composition of RMA and Token Encodings}
\label{sec:rma_codesign}

Building on RMA's three-stage framework, we illustrate its design
flexibility through two examples: jointly designing relation construction
and token encoding, and composing cross-modal interactions through
relation updates.

\paragraph{Relation construction and token encoding.}
We can jointly choose which token groups to pair, which group supplies
the queries, and how to encode the resulting relation tokens. For example,
given groups $X_a$ and $X_b$ at times $u_a<u_b$, LateQ lets $X_b$ query
$X_a$, while EarlyQ swaps their query and key/value roles. One possible
encoding uses the signed span and the querying group's time as the anchor:
\[
\begin{aligned}
(s,e)_{\mathrm{LateQ}}&=(u_b-u_a,\;u_b),\\
(s,e)_{\mathrm{EarlyQ}}&=(u_a-u_b,\;u_a).
\end{aligned}
\]
\delrope{} then uses these coordinates for cross-modal matching.

\paragraph{Composition of relation interactions.}
Within Stage~2, a receiving modality can use its relation tokens to query
another modality's relation bank. The retrieved information is combined
with the receiving relation tokens to form updated representations.
These updated tokens can then serve as keys and values for another
modality's queries in a subsequent interaction.

For example, $B$'s relation
tokens query $A$'s and incorporate the update; $C$ then reads both $A$'s
relation tokens and the updated tokens from $B$. The same relation bank
can also be read by multiple receiving modalities.

\paragraph{Integration of attention outputs.}
Stage~3 lets different constructions and interaction paths contribute
to native or RMA outputs through a common integration operator.
Supplementary Sec.~\ref{app:composition_context} relates these design choices to
prior attention and relational architectures.

\section{Experiments}
\label{sec:experiments}
We evaluate RMA with \delrope{} across five models covering robotic
manipulation, audio generation, and motion estimation. We first compare
task performance against native cross attention. We then use ablations
and diagnostic analyses to evaluate relation designs motivated by the
Multimodal World-State Order Hypothesis, focusing on construction,
temporal encoding, and interaction composition.

\paragraph{Evaluation setup.}
For robotic manipulation, we evaluate FastWAM~\cite{yuan2026fastwam} on
LIBERO~\cite{liu2023libero}, LIBERO-Plus~\cite{fei2025liberoplus}, and
RoboTwin 2.0~\cite{chen2025robotwin2}, and FlowWAM~\cite{chen2026flowwam}
and ME-Dex~\cite{zhang2026medex} on RoboTwin 2.0. We evaluate audio
generation with MMAudio~\cite{cheng2025mmaudio} on
VGGSound~\cite{chen2020vggsound} and motion estimation with Pose2Motion
using real nuScenes CAN records~\cite{caesar2020nuscenes}. Unless
otherwise stated, we use RMA with \delrope{}; Native denotes the cross
attention baseline, retaining each model's original attention mechanism
and positional encoding.

\subsection{Performance Improvements across Multimodal Tasks}
\label{sec:overall}
Table~\ref{tab:main} shows that RMA with \delrope{} improves task performance over native cross attention across all five models with different modality combinations.

In FastWAM, RMA with \delrope{} improves on video-to-action cross attention, achieving 99.05\% success on LIBERO (+0.70~pp), 72.13\% on LIBERO-Plus (+9.92~pp), and 91.35\% on RoboTwin 2.0 (+0.77~pp). In FlowWAM, RMA organizes video-to-flow and video-to-action transfer, increasing action success to 85.35\% on RoboTwin 2.0 (+2.05~pp) compared with cross attention. In ME-Dex, RMA improves on cross attention from vision and touch to action, achieving 88.14\% success on RoboTwin Clean (+0.26~pp) and 57.50\% on RoboTwin Random (+0.68~pp).

In MMAudio, RMA improves on video-to-audio cross attention across all nine metrics (Supplementary Table~\ref{tab:mmaudio_raw}). DeSync decreases to 0.6230 ($-1.21\%$) and FD-VGG to 0.9248 ($-2.73\%$), reflecting better audiovisual synchronization and generation quality.

On real nuScenes CAN data, RMA reduces linear-velocity RMSE to 1.88656\,m/s ($-3.79\%$) relative to pose-to-motion cross attention. These results demonstrate the practical value of organizing cross-modal transfer through relation construction and interaction.

\subsection{Effectiveness of RMA and \delrope{}}
\label{sec:effectiveness}
We assess RMA and \delrope{} through capacity and component comparisons
in FastWAM and temporal encoding ablations in Pose2Motion.

\paragraph{Task performance.}
RMA's EarlyQ configuration reaches 98.667\% LIBERO success with 566.51M
added parameters, compared with 98.250\% for expanded cross attention
with 578.27M added parameters (Table~\ref{tab:fast_ablation}). This
comparison supports allocating attention capacity to relation-mediated
transfer.

The component controls separate relation content from its temporal
organization. With branch capacity and readout time addresses fixed,
cross-frame construction improves mean LIBERO success from 98.183\%
to 98.350\% over same-frame construction, with gains in all three training
seeds. Keeping this cross-frame construction fixed, replacing index RoPE
with \delrope{} raises mean success from 98.283\% to 98.350\%. These
comparisons support both constructing cross-frame relations and organizing
their readout by physical time.

\begin{table}[!t]
\centering\small
\setlength{\tabcolsep}{2.3pt}
\caption{\textbf{FastWAM mechanism and configuration ablations.}
Mean LIBERO success (\%) $\pm$ sample variance (pp\textsuperscript{2}) over
three seeds. Encoding and parameters (millions) refer to the added branch.
All except Expanded CA use RMA (Supplementary Sec.~\ref{app:fast}).}
\label{tab:fast_ablation}
\begin{tabular}{@{}llrrr@{\,$\pm$\,}l@{}}
\toprule
Configuration & Encoding & Params & Rel. & \multicolumn{2}{c}{Mean $\pm$ Var.}\\
\midrule
Expanded CA & None & 578.27 & -- & 98.250 & 0.1525\\
Same-frame, LateQ & \delrope{} & 566.51 & 294 & 98.183 & 0.1408\\
Cross-frame, LateQ & Index RoPE & 566.51 & 294 & 98.283 & 0.0158\\
Cross-frame, LateQ & \delrope{} & 566.51 & 294 & 98.350 & 0.0775\\
Cross-frame, EarlyQ & \delrope{} & 566.51 & 294 & \textbf{98.667} & 0.1258\\
Cross-frame, both & \delrope{} & 566.51 & 588 & 97.950 & 0.0325\\
\bottomrule
\end{tabular}
\end{table}

In Pose2Motion on nuScenes CAN data, point-time RoPE yields similar RMSE
to index RoPE in native cross attention (Table~\ref{tab:time}). With RMA
construction and Stage~1 physical-time encoding fixed, endpoint-based
\delrope{} in Stage~2 lowers linear-velocity RMSE from 1.95677 to
1.88656\,m/s. All four seeds improve, with a 3.58\% mean relative reduction.

Training-trajectory results are provided in Supplementary Sec.~\ref{app:fast_training}.

\subsection{Constructing and Organizing Dynamic Relations}
\label{sec:dynamic_relations}
Under the Multimodal World-State Order Hypothesis, temporal changes in
lower-order states may provide higher-order dynamic cues needed by a
receiving modality (Fig.~\ref{fig:world_state_motivation}). Using these
cues requires relating the interval over which a change occurs to the
target time of the receiving modality. We therefore construct cross-time
relations within RMA and use \delrope{} to organize their temporal spans
and correspondence with receiving queries.

\par\addvspace{6pt}
\noindent
\begin{minipage}{\columnwidth}
\centering
\includegraphics[width=\columnwidth]{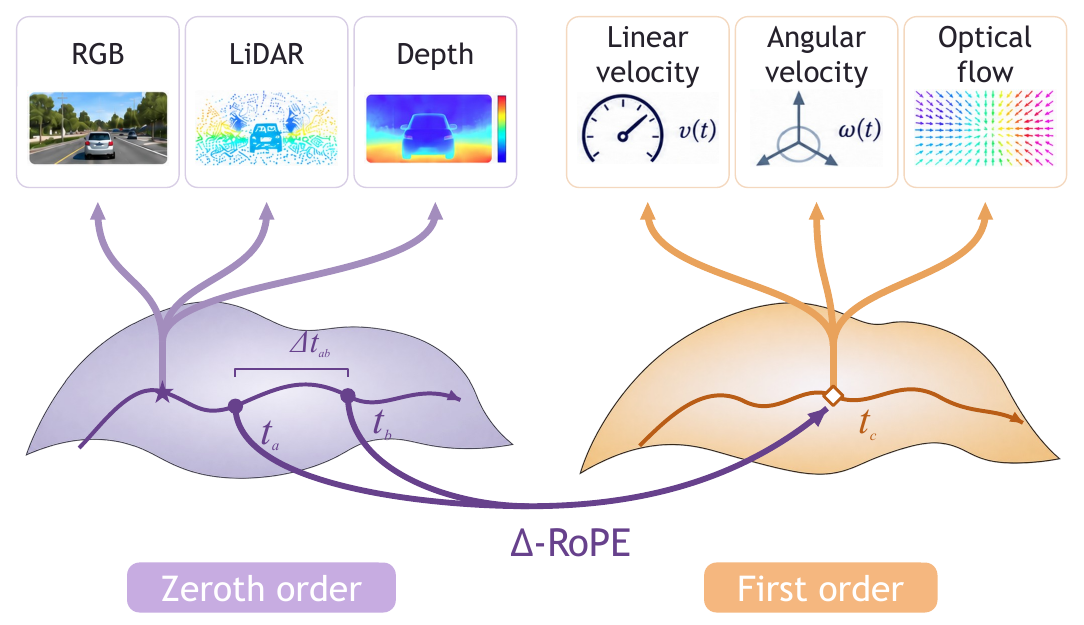}
\captionof{figure}{\textbf{World-state motivation for organizing RMA.}
The schematic illustrates our Multimodal World-State Order Hypothesis,
with example observations associated with zeroth-order states on the
left and first-order states on the right. Cross-time observations at
$t_a$ and $t_b$ can provide dynamic cues for a receiving modality at
$t_c$. Their temporal span and correspondence with the target time
motivate using \delrope{} to organize cross-modal readout.
Supplementary Sec.~\ref{app:scope} discusses the hypothesis.}
\label{fig:world_state_motivation}
\end{minipage}\par\addvspace{6pt}

In FastWAM, Stage~1 reuses the Q/K/V projections of Wan's video
self-attention, while the added relation K/V projections for action
readout are shared across relations within each layer. This allows
relation pairings and coverage to vary without introducing separate
projections for each relation. Other models use similar parameter sharing.

We hypothesize that constructing relation tokens with a consistent
temporal orientation encourages a coherent representation of change for
cross-modal readout. In FastWAM, combining both directions doubles the
relation count from 294 to 588 but yields 97.950\% mean LIBERO success,
below both LateQ (98.350\%) and EarlyQ (98.667\%) at a similar parameter
budget (Table~\ref{tab:fast_ablation}).

\begin{figure}[!t]
\centering
\includegraphics[width=\linewidth,trim=0 21bp 0 9bp,clip]{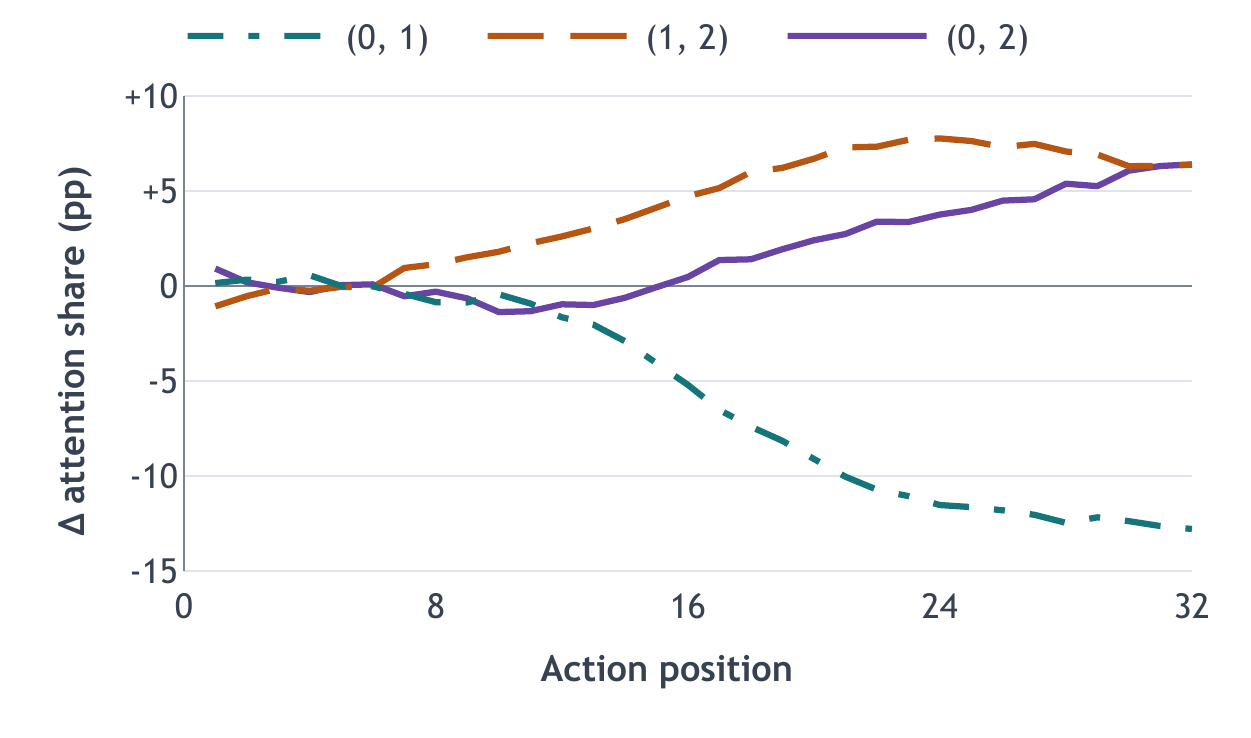}
\caption{\textbf{Action queries shift attention toward later-ending relations.}
Stage~2 attention over 32 action positions, in percentage points relative
to each pair's mean at positions 1--8. Pair indices refer to $(0,16,32)$
control steps. Curves average five fixed clips with fixed head-activity
weights and no smoothing. Supplementary Sec.~\ref{app:action_readout} gives absolute
shares and equal-head results.}
\label{fig:action_readout}
\end{figure}

\paragraph{Action-indexed readout of visual relations.}
Using the reference times in Section~\ref{sec:token_times}, we examine
how action queries read relations
across predicted action positions (Fig.~\ref{fig:action_readout}).

All relation groups are available at every action position. From the
first eight to the last eight predicted action positions, attention to
the earlier-ending $(0,1)$ group decreases from 50.95\% to 38.71\%.
In contrast, the combined share of the later-ending $(1,2)$ and $(0,2)$
groups increases from 49.05\% to 61.29\%. Both trends hold across all
five inspected clips and under equal-head averaging
(Supplementary Sec.~\ref{app:action_readout}). This shift toward later-ending
relations along the predicted action sequence is consistent with the
temporal organization of RMA with \delrope{}.

\subsection{Composing Relations for Physical-Signal Transfer}
\label{sec:tactile}
ME-Dex uses a Mixture-of-Transformers architecture to jointly denoise visual,
tactile, and action tokens. Under our world-state hypothesis, we view vision
and touch as complementary observations at the same world-state order.
Their cross-time relations may therefore provide complementary dynamic
cues, motivating a \emph{relation bridge} that updates tactile relations
with visual dynamic context before action readout. The bridge uses
relation-to-relation matching (Fig.~\ref{fig:architecture}, II), with
tactile relations querying visual relations and \delrope{} encoding both
sets' spans and positions. We compare this composition with direct action
readout of visual and tactile relations (Supplementary Sec.~\ref{app:medex_coverage}).

\begin{table}[!t]
\centering\small
\setlength{\tabcolsep}{3pt}
\caption{\textbf{Composition reverses endpoint preference.}
ME-Dex success (\%) on 10,000 shared live-tactile cases. The bridge
updates tactile relations before action readout. The mean weights Clean
and Random equally (Supplementary Sec.~\ref{app:medex_coverage}).}
\label{tab:medex}
\begin{tabular}{@{}llrrr@{}}
\toprule
Path & Endpoint & Clean & Random & Mean\\
\midrule
Native & -- & 87.88 & 56.82 & 72.35\\
Direct & LateQ & 87.64 & 49.16 & 68.40\\
Direct & EarlyQ & 87.88 & 55.48 & 71.68\\
Bridge & LateQ & \textbf{88.14} & \textbf{57.50} & \textbf{72.82}\\
Bridge & EarlyQ & 87.98 & 51.20 & 69.59\\
\bottomrule
\end{tabular}
\end{table}

The relation bridge reverses the preferred construction: direct readout
favors EarlyQ, whereas the bridge favors LateQ (Table~\ref{tab:medex}).
Adding the bridge increases Random success from 49.16\% to 57.50\% for
LateQ (+8.34~pp), but decreases it from 55.48\% to 51.20\% for EarlyQ
($-4.28$~pp). The LateQ bridge also outperforms native cross attention on
Clean (+0.26~pp) and Random (+0.68~pp).
In two paired manipulation cases, both paths establish contact, but only
the relation bridge completes the hammer-use and bottle-positioning tasks
(Supplementary Sec.~\ref{app:tactile_cases}).

These results show that the task value of relation construction depends on
how the resulting tokens participate in subsequent interactions, supporting
their joint design within RMA. The gains over native cross attention suggest that RMA's
relation composition can help low-dimensional tactile representations
contribute more effectively to action generation in ME-Dex's MoT
architecture~\cite{zhang2026medex}.

\subsection{Relation Selection and Audiovisual Correspondence}
\label{sec:audio}
In MMAudio, we study which visual relations support audio generation by
pairing video time steps separated by different time gaps. Adjacent1 pairs
adjacent steps, Short3 and Main5 include progressively larger gaps, and
Wide8 extends Main5 with longer gaps. The added parameter count and
training and evaluation protocol remain fixed.

\begin{figure}[!t]
\centering
\includegraphics[width=\linewidth,trim=0 18bp 0 9bp,clip]{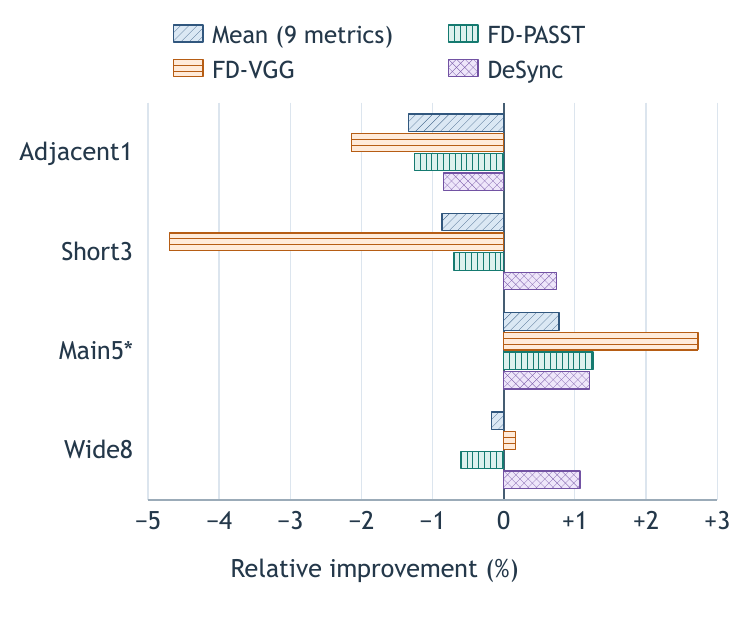}
\caption{\textbf{Relation construction affects audiovisual transfer.}
Relative improvements over Native; positive is better. Mean averages
nine direction-aligned changes. Main5* denotes LateQ. Each RMA setting
adds 233,244 parameters (Supplementary Sec.~\ref{app:mmaudio}).}
\label{fig:mmaudio}
\end{figure}

Adjacent1 underperforms native cross attention, while Short3 improves
DeSync but worsens FD-VGG. Main5 (LateQ) improves all nine metrics,
reducing DeSync from 0.6306 to 0.6230 and FD-VGG from 0.9507 to 0.9248.
Wide8 performs worse than Main5 on all nine metrics, with FD-VGG rising
to 0.9491 (Fig.~\ref{fig:mmaudio}; Supplementary Table~\ref{tab:mmaudio_raw}).

Two qualitative examples further illustrate these gains: Main5 produces
sounds near both visible sparks and retains the golf-impact sound with
fewer preceding sound bursts than native cross attention
(Supplementary Sec.~\ref{app:audio_cases}).
These results show that selecting temporal relation sets within RMA can
improve both audiovisual synchronization and generation quality.

\begin{samepage}
\paragraph{Temporal responses of Wan RGB latents.}
Perturbing either four-frame group yields the largest responses in its
corresponding slice (Table~\ref{tab:vae_probe_main}). Earlier frames can
also affect later slices: $x_0$'s mean texture response peaks in $z_1$.
The timestamps in Section~\ref{sec:token_times} thus locate
representations that can carry earlier observations.

\par\addvspace{3pt}
\noindent
\begin{minipage}{\columnwidth}
\centering\small
\setlength{\tabcolsep}{2pt}
\captionof{table}{\textbf{Temporal responses of Wan RGB latents.}
Input-normalized RMS for texture / translation, averaged over 68 clips
and individual frame interventions within each group. Times are in
control steps; bold marks each perturbation's largest mean
(Supplementary Sec.~\ref{app:vae_time}).}
\label{tab:vae_probe_main}
\begin{tabular}{@{}l*{3}{r@{\,/\,}l}@{}}
\toprule
Group (time) & \multicolumn{2}{c}{$z_0$} & \multicolumn{2}{c}{$z_1$} & \multicolumn{2}{c}{$z_2$}\\
\midrule
$x_0$ (0) & $2.23$ & $\mathbf{4.72}$ & $\mathbf{2.72}$ & $4.25$ & $0.70$ & $0.85$\\
$x_1$--$x_4$ (16) & $0.00$ & $0.00$ & $\mathbf{5.35}$ & $\mathbf{6.38}$ & $1.69$ & $2.06$\\
$x_5$--$x_8$ (32) & $0.00$ & $0.00$ & $0.00$ & $0.00$ & $\mathbf{5.81}$ & $\mathbf{6.85}$\\
\bottomrule
\end{tabular}
\end{minipage}\par\addvspace{3pt}
\end{samepage}

\subsection{Physical-Time Encoding for Constructed Relations}
\label{sec:time}
Pose2Motion provides a concrete setting for our world-state hypothesis by
estimating linear velocity from timestamped pose histories. Position
changes provide velocity cues whose interpretation depends on their
duration and timing relative to the query. RMA constructs relations
between pose observations, and endpoint-based \delrope{} uses both
endpoint timestamps to organize their readout. Native cross attention
yields similar RMSE with index and point-time RoPE (1.96092 and
1.96164\,m/s; Table~\ref{tab:time}). With RMA construction and Stage~1
physical-time encoding fixed, adding \delrope{} in Stage~2 reduces RMSE
from 1.95677 to 1.88656\,m/s. All four seeds improve, with a 3.58\% mean
relative reduction (Supplementary Sec.~\ref{app:pose2motion_protocol}).

\par\addvspace{3pt}
\noindent\begin{minipage}{\columnwidth}
\centering\small
\setlength{\tabcolsep}{5pt}
\captionof{table}{\textbf{Physical-time readout in Pose2Motion.}
Linear-velocity RMSE (m/s), averaged over four training seeds.
The RMA construction is fixed in the last two rows.}
\label{tab:time}
\begin{tabular}{lr}
\toprule
Interaction / readout & Linear RMSE $\downarrow$\\
\midrule
CA / index RoPE & 1.96092\\
CA / point-time RoPE & 1.96164\\
RMA / no Stage~2 rotation & 1.95677\\
\shortstack[l]{RMA / \delrope{}\\ (endpoint realization)} & \textbf{1.88656}\\
\bottomrule
\end{tabular}
\end{minipage}\par\addvspace{3pt}

\subsection{RMA across Model Architectures}
\label{sec:architectures}
\label{sec:unified}
RMA adapts relation construction and readout to different architectures:
modality experts in FastWAM and ME-Dex, joint attention in MMAudio, and a
dedicated motion query in Pose2Motion. Model-specific implementations are
detailed in Supplementary Sec.~\ref{app:host_instantiations}.

FlowWAM illustrates how RMA extends cross-modal information transfer
within the pretrained Wan2.2 backbone, where self-attention connects RGB
and optical-flow tokens. RMA constructs a shared set of RGB relations
for flow queries within the backbone and action queries in a separate
stream. This combined configuration improves mean RoboTwin 2.0 success
from 83.30\% to 85.35\%.

\paragraph{Computational cost.}
RMA adds 566.51M parameters (8.42\%) to FastWAM and 0.233M (0.15\%) to
MMAudio. With the same execution optimizations applied to RMA and native
cross attention, the measured inference overhead is 21.76\% for FastWAM
(LateQ) and 11.47\% for MMAudio. Full parameter counts, training and
inference costs, and workload definitions are provided in
Supplementary Sec.~\ref{app:cost}.

\section{Conclusion}
We introduced RMA, a three-stage framework for constructing relations
within modalities and integrating their cross-modal readouts with native
attention. Guided by the Multimodal World-State Order Hypothesis, we
introduced \delrope{} to organize RMA's temporal relations and cross-modal
interactions on a shared physical timeline for multimodal world models.
Across five evaluated models, RMA with \delrope{} improves task
performance over native cross attention. The composition ablations show
that whether the same cross-modal relation update improves information
transfer through cross attention depends on relation construction,
supporting the joint design of relation construction and interaction.

\clearpage
{\fontsize{9pt}{10pt}\selectfont
\setlength{\bibsep}{0pt}
\bibliographystyle{ieeenat_fullname}
\bibliography{references}
}

\clearpage
\setlength{\textwidth}{6.55in}
\setlength{\textheight}{9.25in}
\setlength{\oddsidemargin}{-0.025in}
\setlength{\evensidemargin}{-0.025in}
\onecolumn
\pdfbookmark[0]{Supplementary Material}{supplementary-material}
\begin{center}
{\Large\bfseries Supplementary Material}
\end{center}

\noindent Sections A--M and Tables 6--17 contain the supporting results.
References to Tables 1--5, Figures 1--5, and Eqs.~(1)--(5) refer to the
main text.

\appendix
\raggedbottom 
\section{Model Instantiations and Temporal Coordinates}
\label{app:host_instantiations}
The four generative models integrate relation readouts with native
interaction, using the backbone's projection, normalization, gating,
and spatial-coordinate layout. Pose2Motion feeds relation
readouts directly to its prediction head.

\paragraph{FastWAM and FlowWAM.}
Construction matches spatial features from paired visual latents
within each native attention head. In the three-latent FastWAM layout,
each latent contains 98 spatial slots; three pairs yield 294 relation
tokens. Each 128-dimensional readout head separately encodes temporal
span, anchor, height, and width. Visual anchors $(0,16,32)$ and action
queries use the same control-step unit (Appendix~\ref{app:vae_time}).
Relation gates initialize to zero. Appendix~\ref{app:fast} describes
how the endpoint variants change addressing and visibility.
FlowWAM shares RGB relations between flow queries inside Wan's unified
RGB/flow layout and the action stream, using separate readout
projections. 

\paragraph{ME-Dex.}
Action queries read visual and tactile relations. The bridge first
lets tactile-relation queries read visual-relation keys and values,
then updates the layer-local tactile relations:
\begin{equation}
\widehat C^T=C^T+\tanh(\gamma)W_O
\Psi(C^T,C^V).
\end{equation}
Action queries subsequently read the original visual relations and
updated tactile relations. The bridge uses one head of width 128,
split evenly between span and anchor rotations, with a zero-initialized
scalar gate. Action readout uses 24 heads of width 128 and zero-initialized
per-head gates. The rotary coordinates use a shared 0.18\,s unit.

\paragraph{MMAudio.}
Stage 1 matches the seven video feature slots at each endpoint,
producing seven relations per temporal pair. Video presentation times
and audio latent anchors $t_c=0.016+0.032c$ seconds use a common
origin and 32\,ms unit. Each head divides channels equally between
span and anchor rotations. The endpoint comparison changes Stage 1
query roles while fixing Stage 2 addresses. The relation branch uses
zero-initialized per-head gates and a bias-free projection with the
native audio output weights.

\paragraph{Pose2Motion.}
The model projects at most 64 nine-dimensional pose observations into
128-dimensional features with four heads. A learned motion query
reads these features or their relations at its supplied timestamp and
maps the readout through a common motion-prediction head. Stage 1 uses physical-time
rotary matching and retains each selected attention contribution
$c_{ij}=\alpha_{ij}V_j$ before summation. Bidirectional index offsets
1--5 select at most 610 directed edges; their recorded endpoint times
determine temporal support. Stage 2 feeds an ungated relation readout
directly to the motion-prediction head.

The motion instance uses endpoint-based interval rotation. For pair
$(t_i,t_j)$, let $c=(t_i+t_j)/2$ and $h=(t_j-t_i)/2$. Alternating rotary
planes assign keys the coordinates $c+h$ and $c-h$, and assign the
query its time $\tau$. Thus, each plane compares one physical endpoint
with the query in units of 0.02\,s. Pose2Motion encodes interval
support through endpoint phases. The generative models encode interval
support through separate span and anchor coordinates as in Eq.~\eqref{eq:delta_score}.
\section{Temporal Addresses after 3D-VAE Compression}
\label{app:vae_time}

\paragraph{Assigning time to token groups.}
We study temporal compression in the Wan video-model
family~\cite{wanteam2025wan}, using its Wan2.2 VAE implementation.
The temporal index of a video latent provides the grouping used by RMA.
All spatial tokens and channels in a latent slice share its reference
time.
For input observations $x_0,\ldots,x_{4N}$ at times
$\tau_0,\ldots,\tau_{4N}$, the Wan2.2 encoder produces $N+1$ temporal
slices. It processes $x_0$ first, then four new frames per slice,
retaining temporal convolutional state between groups.
We use the endpoint convention $r_0=\tau_0$ and
$r_j=\tau_{4j}$ for $j\geq1$.
Table~\ref{tab:vae_time_assignment} gives the nine-frame example.
Relation matching uses these timestamps to address latent slices
whose features can incorporate earlier frames.

\begin{appendixtable}
\centering
\small
\setlength{\tabcolsep}{4pt}
\caption{\textbf{Temporal addresses under $1+4N$ compression.}
Nine observations sampled every four control steps produce three latent
slices. Times are relative to the initial observation, in control-step
units. The input column lists the frames first consumed at each slice.}
\label{tab:vae_time_assignment}
\begin{tabular}{lccc}
\toprule
Slice & Input frames & Control steps & Reference $r_j$\\
\midrule
$z_0$ & $x_0$ & $0$ & $0$\\
$z_1$ & $x_1,\ldots,x_4$ & $4,8,12,16$ & $16$\\
$z_2$ & $x_5,\ldots,x_8$ & $20,24,28,32$ & $32$\\
\bottomrule
\end{tabular}
\end{appendixtable}

\paragraph{Shared probe setup.}
Both probes use the frozen Wan2.2 VAE and the same 68 nine-frame
LIBERO clips, evenly drawn from the four suites. The inputs combine
main and wrist views. Each intervention adds a zero-mean texture or
shifts the image horizontally. The probe compares the VAE posterior
means under equal positive and negative perturbations. For output slice $j$, the input-normalized
response is
\begin{equation}
g_j=\frac{\operatorname{RMS}\!\left((z_j^{+}-z_j^{-})/2\right)}
{\operatorname{RMS}\!\left((x^{+}-x^{-})/2\right)},
\label{eq:vae_probe_gain}
\end{equation}
where the denominator is measured over the full input clip.

\paragraph{All-frame response probe.}
Table~\ref{tab:vae_allframe_responses} gives the per-frame means
underlying main-paper Table~\ref{tab:vae_probe_main}.

All 1,088 interventions on the two four-frame groups produce their
largest responses in the corresponding slice. Initial-frame texture
perturbations peak in $z_1$ in all 68 clips; initial-frame
translations peak in $z_0$ in 58 clips and in $z_1$ in the remaining 10.
Later-frame interventions have exactly zero earlier-slice responses,
while earlier inputs can affect later slices.

\begin{appendixtable}
\centering\small
\setlength{\tabcolsep}{8pt}
\caption{\textbf{All-frame responses to single-frame perturbations.}
Each row averages 68 clips. Responses follow Eq.~\eqref{eq:vae_probe_gain};
bold marks the largest mean within each perturbation family. Displayed zeros are exact.}
\label{tab:vae_allframe_responses}
\begin{tabular}{lrrrrrr}
\toprule
& \multicolumn{3}{c}{Texture} & \multicolumn{3}{c}{Translation}\\
\cmidrule(lr){2-4}\cmidrule(lr){5-7}
Input frame & $z_0$ & $z_1$ & $z_2$ & $z_0$ & $z_1$ & $z_2$\\
\midrule
$x_0$ & 2.232 & \textbf{2.715} & 0.701 & \textbf{4.723} & 4.249 & 0.853\\
$x_1$ & 0.000 & \textbf{5.583} & 1.204 & 0.000 & \textbf{5.822} & 1.145\\
$x_2$ & 0.000 & \textbf{5.593} & 1.102 & 0.000 & \textbf{6.286} & 1.254\\
$x_3$ & 0.000 & \textbf{5.482} & 1.056 & 0.000 & \textbf{6.732} & 1.307\\
$x_4$ & 0.000 & \textbf{4.732} & 3.409 & 0.000 & \textbf{6.658} & 4.531\\
$x_5$ & 0.000 & 0.000 & \textbf{6.303} & 0.000 & 0.000 & \textbf{6.178}\\
$x_6$ & 0.000 & 0.000 & \textbf{6.097} & 0.000 & 0.000 & \textbf{6.839}\\
$x_7$ & 0.000 & 0.000 & \textbf{5.798} & 0.000 & 0.000 & \textbf{7.197}\\
$x_8$ & 0.000 & 0.000 & \textbf{5.041} & 0.000 & 0.000 & \textbf{7.190}\\
\bottomrule
\end{tabular}
\end{appendixtable}

\paragraph{Channel and temporal-mode diagnostics.}
Using the same encoder, weights, and clips, this probe applies
single-frame perturbations and common and nonconstant temporal modes
to the two four-frame groups.

\begin{appendixtable}
\centering
\small
\setlength{\tabcolsep}{7pt}
\caption{\textbf{Distributed temporal responses in compressed latents.}
Each row averages 68 clips from the channel and temporal-mode probe.
$F_1$--$F_4$ are the four positions within
the perturbed group; entries are the target-slice gain in
Eq.~\eqref{eq:vae_probe_gain}. Entropy measures how evenly a channel
responds across these positions, normalized by $\log 4$ and averaged
over channels and clips. Common and nonconstant columns summarize
separate temporal-mode perturbations with the same input normalization.}
\label{tab:vae_probe}
\begin{tabular}{llrrrrrrr}
\toprule
Perturbation & Slice & $F_1$ & $F_2$ & $F_3$ & $F_4$ & Entropy & Common & Nonconstant\\
\midrule
Additive texture & $z_1$ & 5.582 & 5.593 & 5.482 & 4.732 & 0.945 & 2.377 & 6.149\\
Additive texture & $z_2$ & 6.303 & 6.097 & 5.798 & 5.041 & 0.944 & 2.652 & 6.750\\
Horizontal translation & $z_1$ & 5.822 & 6.286 & 6.732 & 6.658 & 0.955 & 3.923 & 4.362\\
Horizontal translation & $z_2$ & 6.178 & 6.839 & 7.197 & 7.190 & 0.955 & 4.291 & 4.546\\
\bottomrule
\end{tabular}
\end{appendixtable}

\paragraph{Temporal sensitivity.}
All four positions affect the target latent, and their ordering depends
on the perturbation (Table~\ref{tab:vae_probe}). The fourth frame is
less influential than the first three on average for additive texture,
but more influential for translation. For channel $c$, let $a_{c,i}$
be the spatial RMS response to perturbing position $i$ and normalize
$p_{c,i}=a_{c,i}/\sum_{k=1}^{4}a_{c,k}$.
The entropy $-\sum_i p_{c,i}\log p_{c,i}/\log4$ averages
0.944--0.955, indicating responses distributed across frame positions.

Common-mode perturbations act equally on all four frames. Nonconstant
modes vary across frames and have zero temporal mean. The nonconstant
column averages three texture patterns or two translation patterns.
Both modes elicit responses, so a slice carries information beyond
both its assigned endpoint and pure frame differences.

\section{Paired Qualitative Cases}
\label{app:qualitative}
These are selected illustrations;
Tables~\ref{tab:medex} and~\ref{tab:mmaudio_raw} report the aggregate results.

\subsection{Relation Composition in Tactile Manipulation}
\label{app:tactile_cases}
\paragraph{Paired trajectories and tactile observations.}
We compare Direct LateQ and Bridge LateQ on two matched RoboTwin cases:
hammering a block in Clean and positioning a bottle in Random. Within
each pair, the initial scene, instruction, and random conditions match.
Bridge LateQ updates tactile relations with visual relations before
action readout.

Figures~\ref{fig:demo_hammer} and~\ref{fig:demo_bottle} show camera views
and simulated tactile force from replay. These cases show both policies
establishing contact, with Bridge LateQ succeeding and Direct LateQ
failing. The Direct LateQ panels show the first 128 steps; failure is
determined over the full episode.

\begin{appendixfigure}
\centering
\includegraphics[width=0.61\linewidth]{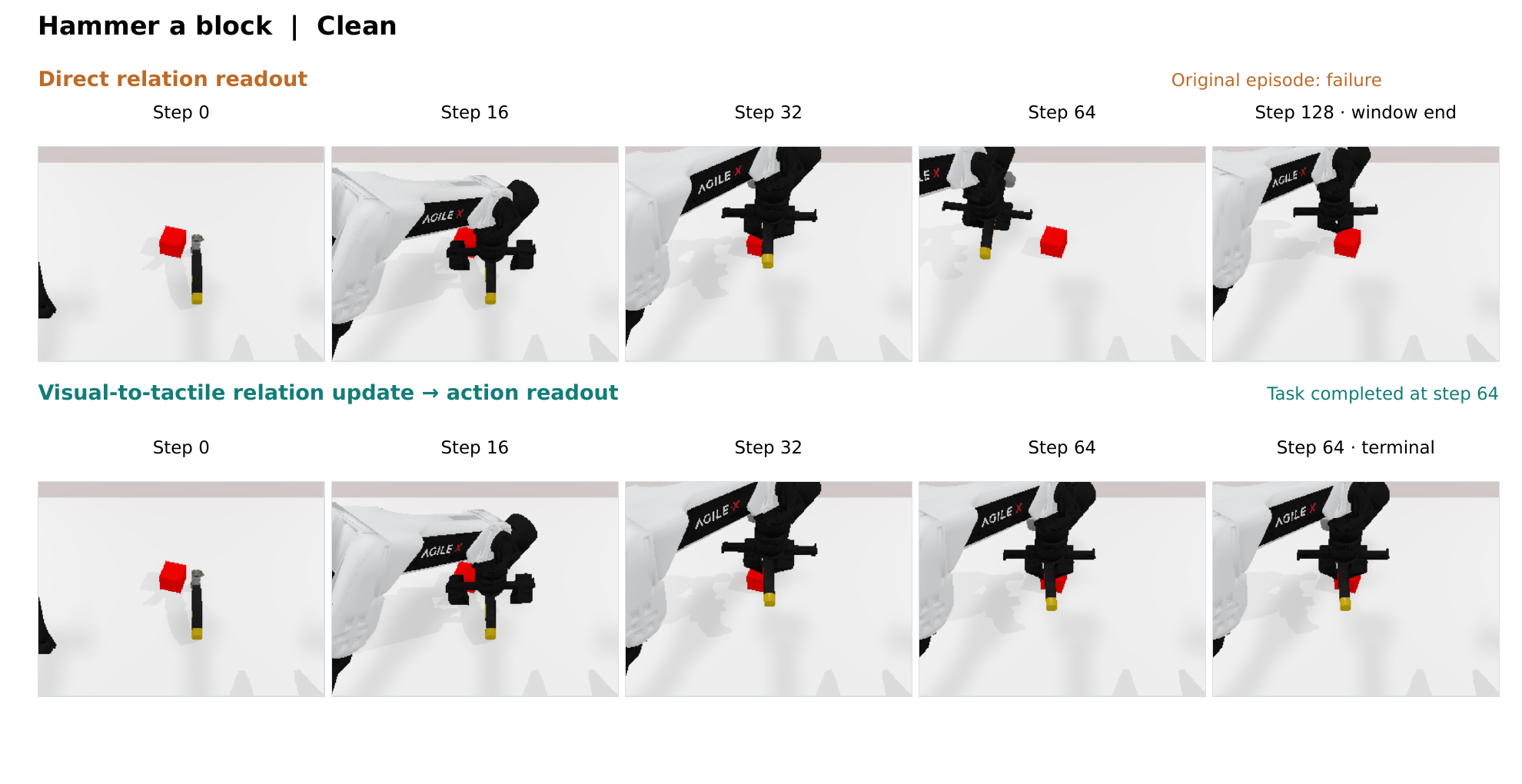}
\vspace{2pt}
\includegraphics[width=0.61\linewidth]{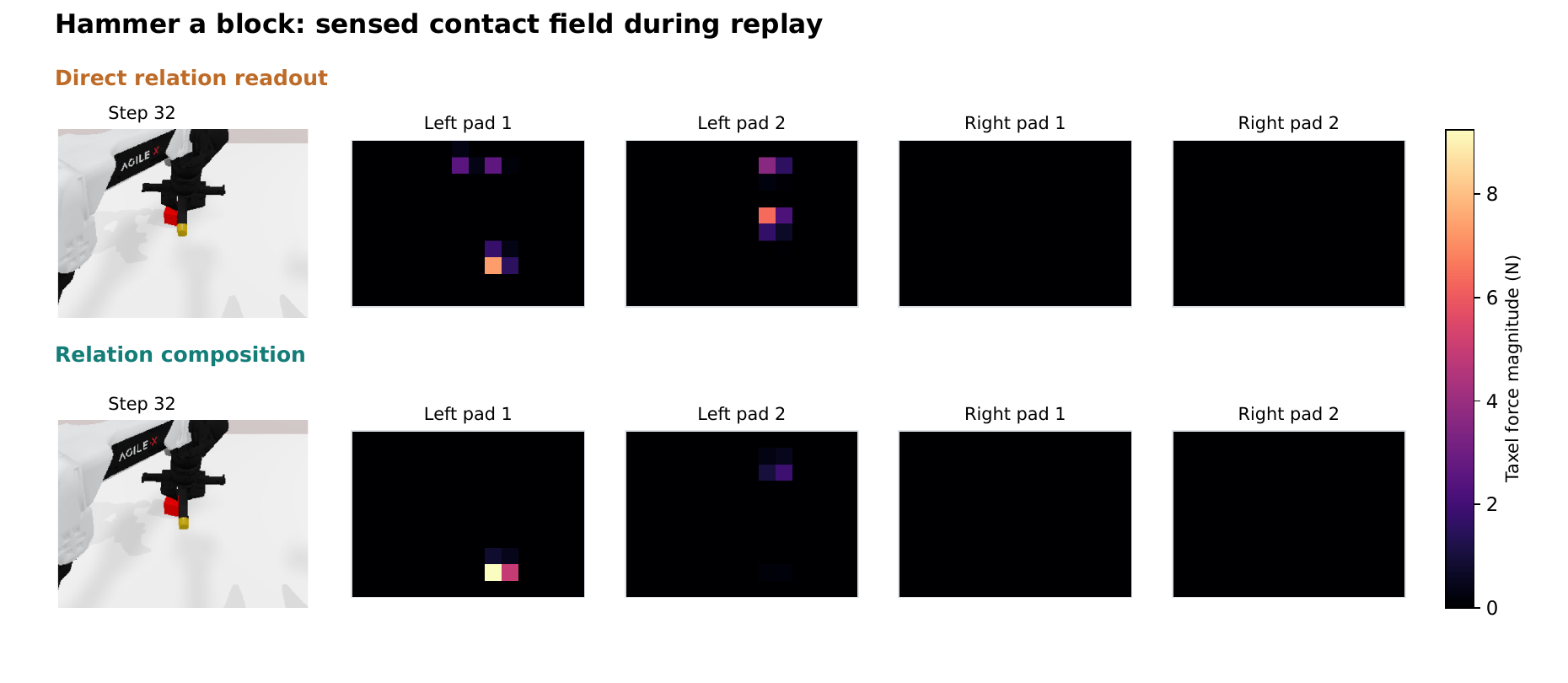}
\caption{\textbf{Composing relations changes a tool-use trajectory.}
Bridge LateQ meets the hammer--block contact and planar positioning
criteria at step~64. Direct LateQ fails the full evaluation. Columns
align control steps. The lower panel shows tactile force at step~32.}
\label{fig:demo_hammer}
\end{appendixfigure}

\begin{appendixfigure}
\centering
\includegraphics[width=0.61\linewidth]{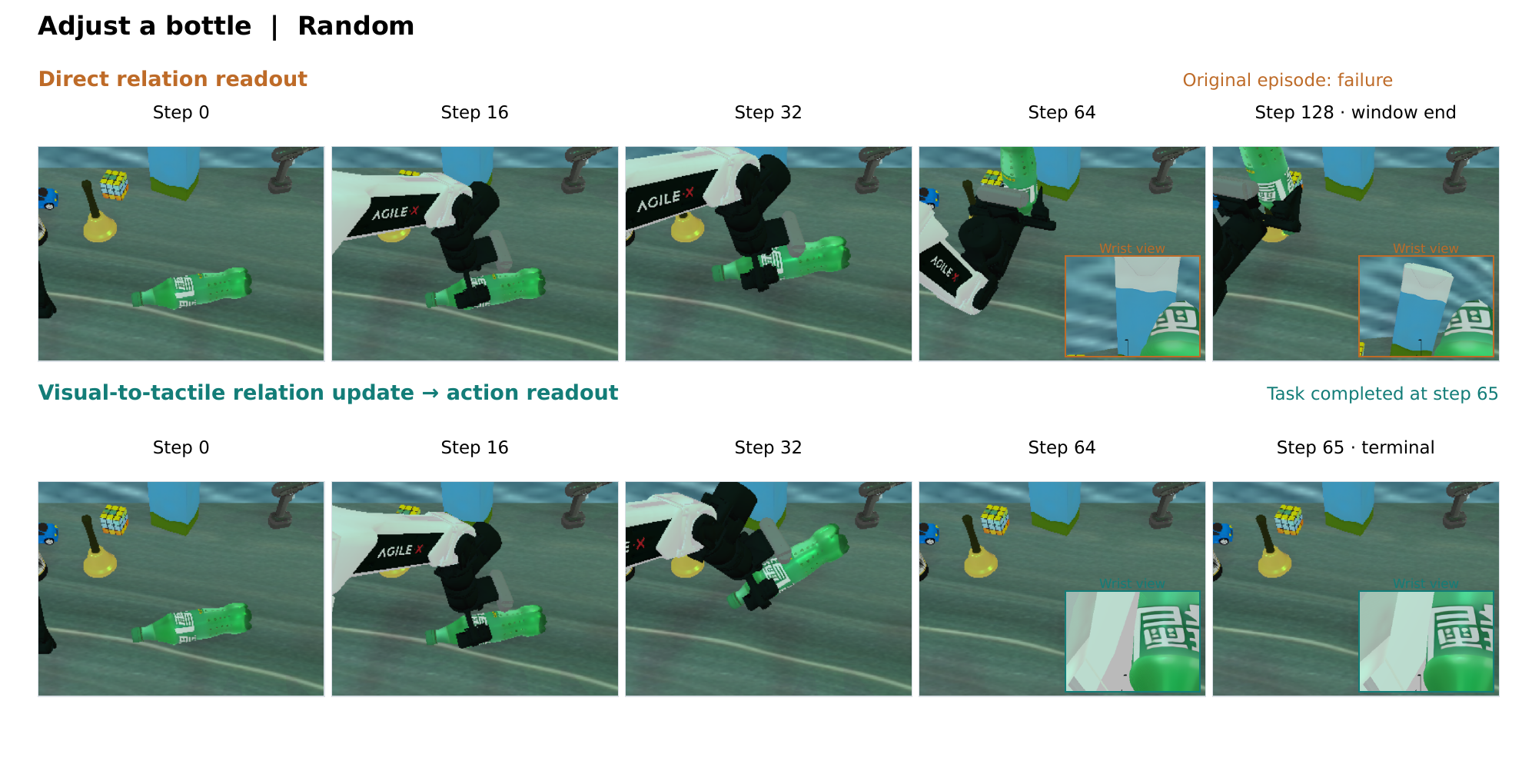}
\vspace{2pt}
\includegraphics[width=0.61\linewidth]{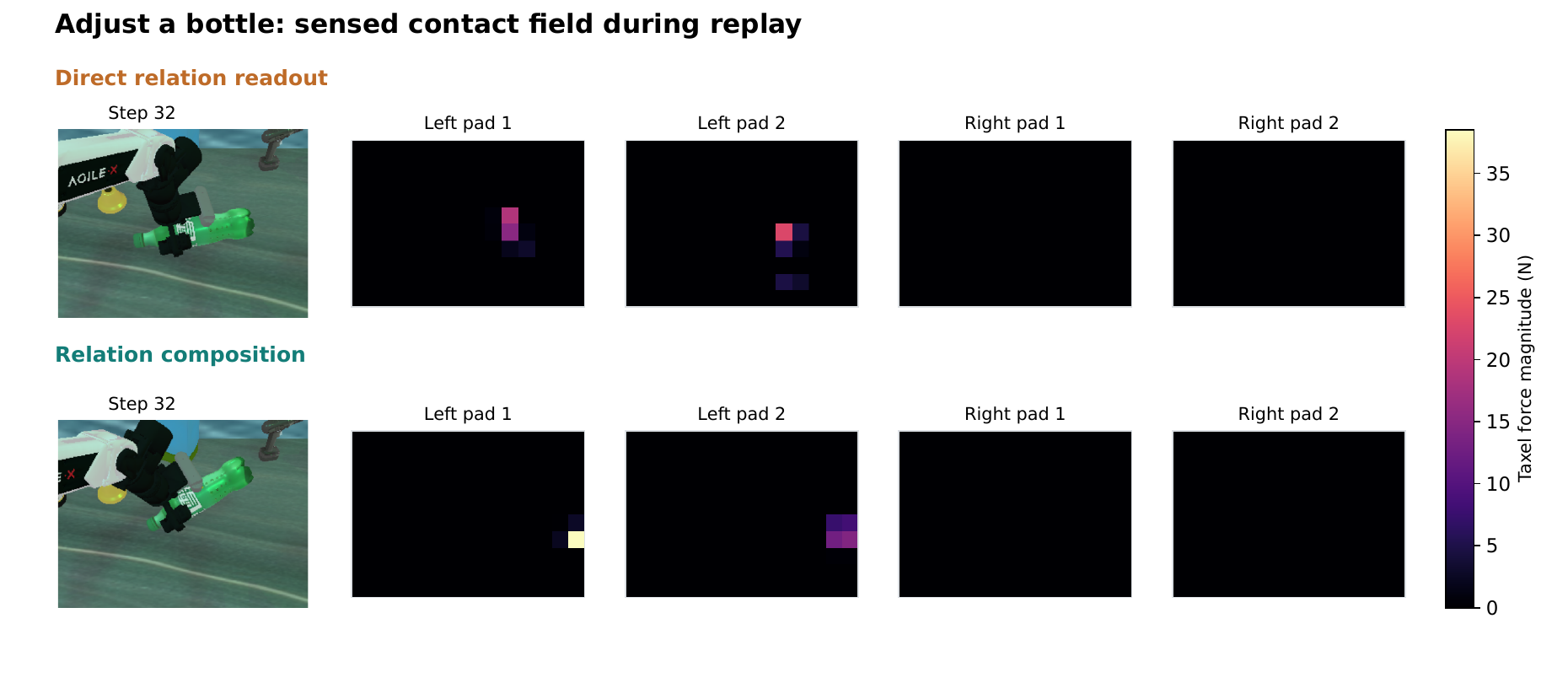}
\caption{\textbf{Relation composition in a randomized manipulation scene.}
Both policies grasp and lift the bottle. Bridge LateQ completes the
side-and-height target at step~65. Direct LateQ fails the full evaluation.
Wrist-view insets show the bottle when it leaves the head camera's view.
The lower panel shows tactile force at step~32.}
\label{fig:demo_bottle}
\end{appendixfigure}

\subsection{Relation Sets and Audiovisual Events}
\label{app:audio_cases}
\paragraph{Paired clips and visualization.}
Figures~\ref{fig:demo_sparks} and~\ref{fig:demo_golf} show video frames
and spectrograms for Native, Adjacent1, Short3, Main5, and Wide8.
The configurations use matched inputs and generation settings
(Appendix~\ref{app:mmaudio}). Spectrograms share a magnitude scale,
and event guides follow the video timestamps. Both clips illustrate
cases where Main5 has lower DeSync than Native.

\begin{appendixfigure}
\centering
\includegraphics[width=0.70\linewidth]{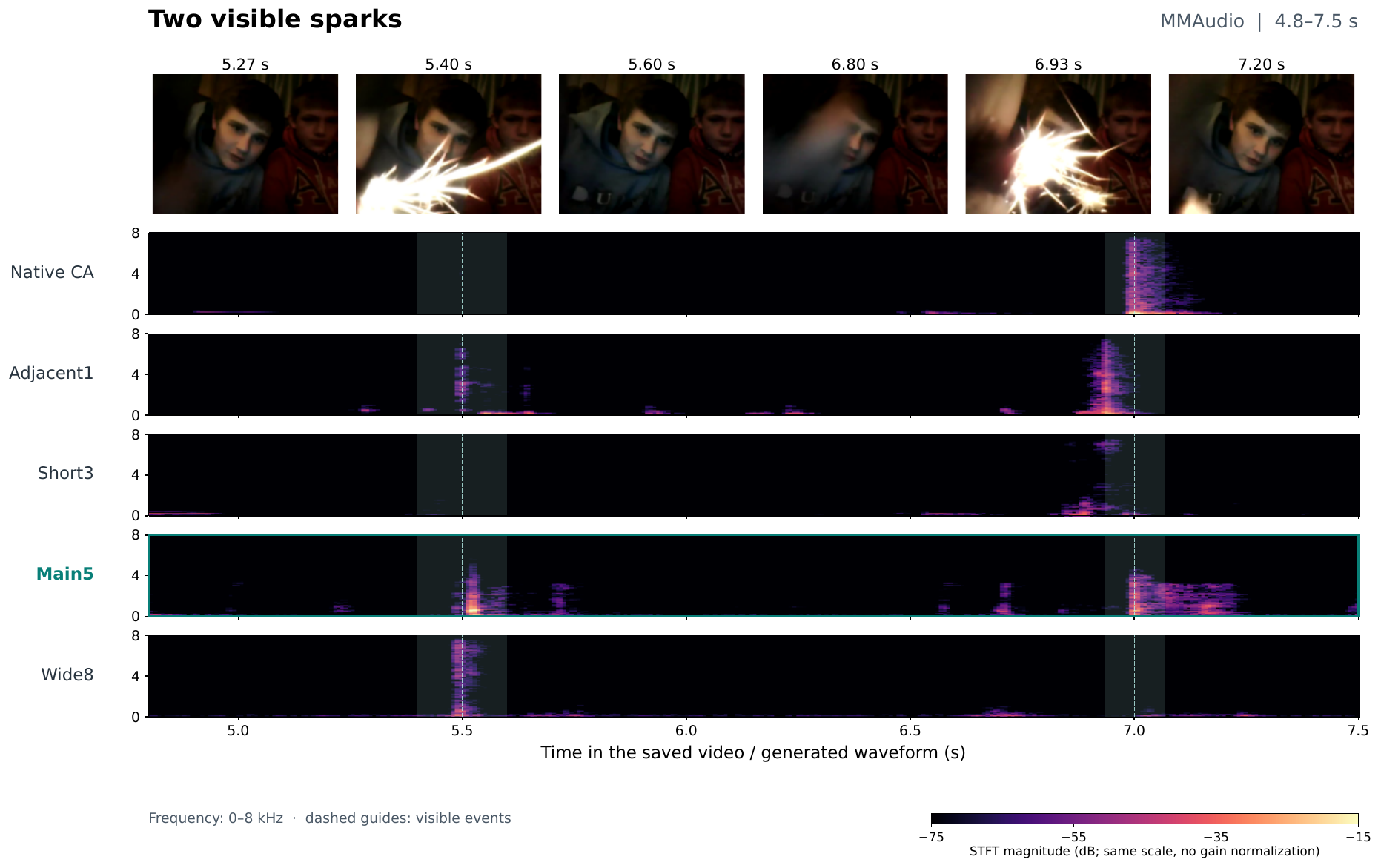}
\caption{\textbf{Relation-set choices change which visible events receive sound.}
Two sparks in one fixed video are paired with spectrograms of the original generated
audio. Main5 has a localized transient at both events; Native and
Short3 lack a comparable first transient, while Wide8 lacks the second.
Adjacent1 also retains both. Shaded intervals and dashed guides mark
the visible events on the original timeline.}
\label{fig:demo_sparks}
\end{appendixfigure}

\begin{appendixfigure}
\centering
\includegraphics[width=0.70\linewidth]{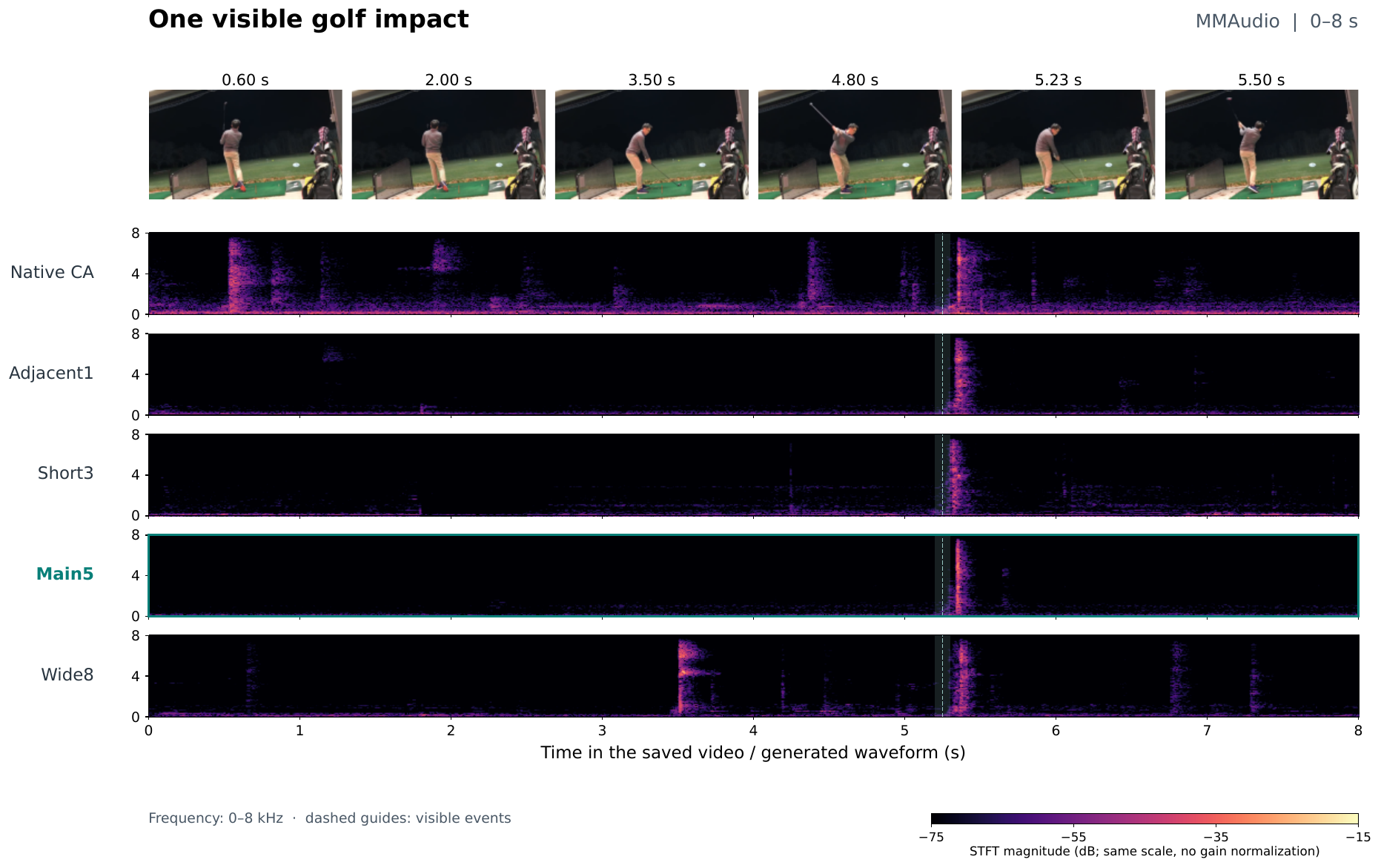}
\caption{\textbf{Relation-set choices affect acoustic activity around an isolated action.}
Main5 preserves the golf-impact transient and produces fewer prominent
pre-impact transients than Native. Wide8 adds a prominent pre-impact
transient. Adjacent1 and Short3 also preserve the impact sound.}
\label{fig:demo_golf}
\end{appendixfigure}
\section{Evaluation Protocols and Reporting}
\label{app:protocols}
Table~\ref{tab:main} uses the model-specific comparisons described below.
MMAudio's training and evaluation details are given in
Appendix~\ref{app:mmaudio}; ME-Dex's common full evaluation is described in
Appendix~\ref{app:medex_coverage}.

\paragraph{FastWAM.}
Table~\ref{tab:main} reports the best LIBERO run for each method. The RMA
construction study evaluates three seeds at 21,700 updates
(Appendix~\ref{app:fast}). The Native reference covers two seeds. RoboTwin uses
10,000 episodes per RMA configuration; Native is the
published reference. On LIBERO-Plus we evaluate the LIBERO-trained policy zero-shot on
10,030 variants.
The FastWAM and 4D-WAM references below are reported by
4D-WAM~\cite{yang2026fourDwam}.

\begin{appendixtable}
\centering\small
\setlength{\tabcolsep}{4pt}
\caption{LIBERO-Plus success rates (\%).}\label{tab:libero_plus}
\begin{tabular}{lrrr}
\toprule
Perturbation & FastWAM & 4D-WAM & RMA\\
\midrule
Camera viewpoints & 27.89 & 45.15 & 47.59\\
Initial states & 60.90 & 64.26 & 69.23\\
Language instructions & 89.26 & 90.63 & 94.93\\
Lighting & 86.73 & 94.29 & 94.57\\
Background textures & 49.26 & 57.71 & 60.13\\
Sensor noise & 51.09 & 69.08 & 62.90\\
Object layouts & 74.82 & 79.21 & 79.21\\
Overall & 62.21 & 71.01 & 72.13\\
\bottomrule
\end{tabular}
\end{appendixtable}

\paragraph{FlowWAM.}
\label{app:flow_protocol}
We report the checkpoint at 20K updates. Each configuration is evaluated on 50 tasks in two domains with 20 episodes per task/domain, giving 2,000 episodes. Native achieves 81.20\% on Clean and 85.40\% on Random; RMA achieves 85.80\% and 84.90\%, respectively. The equal-domain means are 83.30\% and 85.35\%. The experiment measures action success when both flow and action queries
read the shared RGB relation set.

\subsection{Pose2Motion}
\label{app:pose2motion_protocol}
For a query at time $\tau$, all four configurations take the most recent
64 or fewer CAN pose observations in $[\tau-1.3\,\mathrm{s},\tau]$.
A learned motion query feeds a six-dimensional prediction head trained
with normalized MSE. Evaluation uses the middle eligible query time in
each window.

\paragraph{Cross attention controls.}
Both CA configurations directly read pose tokens. Index RoPE assigns
keys indices $0$ through $L-1$ and the query index $L$, with a padded
window length $L=64$ and validity masks on the keys. Point-time RoPE uses
the recorded observation times and query time in units of $0.02\,\mathrm{s}$.
Both configurations use the same physical-time window to select observations.

\paragraph{Relation readout controls.}
The two RMA configurations share relation construction, projections,
and prediction head. One leaves Stage~2 queries and keys unrotated; the
other uses the endpoint rotations defined in
Appendix~\ref{app:host_instantiations}. The architecture comparison activates
102,406 parameters for CA and 151,942 for RMA. Both RMA variants activate
the same set of parameters.

\paragraph{Training and evaluation.}
All configurations share the data split and initialization within each
of four seeds. All use the same AdamW schedule for 6,000 updates.
Final models are evaluated on 2,509 queries across 80 validation scenes.
Table~\ref{tab:pose_linear_seeds} reports RMSE pooled over queries and the three linear-velocity components
for each seed. We average those RMSEs across seeds and compute percentage
changes within each paired seed before averaging.

\begin{appendixtable}
\centering\scriptsize
\setlength{\tabcolsep}{3pt}
\caption{\textbf{Pose2Motion linear-velocity RMSE by paired run.}
RMSE is in m/s. The two RMA configurations share the same relation construction; their difference is the Stage~2 temporal readout.}
\label{tab:pose_linear_seeds}
\label{tab:pose_main_complete}
\begin{tabular}{lrrrr}
\toprule
Pair & \shortstack{CA /\\index} & \shortstack{CA /\\point time} & \shortstack{RMA /\\no Stage~2 time} & \shortstack{RMA /\\\delrope{}}\\
\midrule
1 & 1.965194 & 1.965599 & 1.962731 & 1.876783\\
2 & 1.965264 & 1.967874 & 1.924727 & 1.884717\\
3 & 1.959417 & 1.956294 & 1.969657 & 1.910203\\
4 & 1.953785 & 1.956788 & 1.969949 & 1.874526\\
\midrule
Mean & 1.960915 & 1.961639 & 1.956766 & 1.886557\\
\bottomrule
\end{tabular}
\end{appendixtable}

\section{FastWAM Ablation Implementations}
\label{app:fast}
\paragraph{Common RMA pathway.}
RMA retains the native joint attention and adds relation readout at 30 paired video--action layers. At nine-frame inference, the video encoder produces three latent time slices, each containing 98 spatial tokens. The pairs $(0,1)$, $(1,2)$, and $(0,2)$ yield 294 relation tokens per layer for a single direction. Stage~1 reuses the video attention projections and native Q/K positional encoding. Dedicated projections map the resulting relation content to keys and values for action readout; a per-head gate integrates this update with the native action attention output.

\paragraph{Expanded cross attention.}
This reference retains native joint attention and adds a separate action-query/video-key-value attention branch at each layer, with independent Q/K/V/output projections and a per-head gate. The added branch has 578.27M trainable parameters and uses unrotated
queries and keys. The original joint path retains its rotary encoding.
The branch is labeled ``None'' in the added-branch encoding column. The control is comparable in parameter count and has a different FLOP budget.

\paragraph{Same-frame content control.}
For a nominal pair $a<b$, LateQ constructs $\operatorname{Attn}(Q_b,K_a,V_a)$. The same-frame control replaces this with $\operatorname{Attn}(Q_b,K_b,V_b)$ while retaining the pair list, relation count, projections, gates, and nominal nonzero span/anchor addresses. This isolates the content supplied by Stage~1 at fixed
readout addresses.

\paragraph{Index-RoPE readout control.}
This variant changes the readout coordinates while holding cross-frame
construction fixed. Relation tokens are flattened by pair offset, early endpoint, and spatial order. If $r_{ab}$ is the pair rank and $p$ the spatial position, the relation index is $\iota_{abp}=98r_{ab}+p$. The index control sets the first temporal rotary coordinate to zero and the second to $\iota_{abp}$; action queries use their zero-based sequence positions. Spatial rotations, unrotated values, projections, gates, and relation count remain unchanged. The \delrope{} variant uses signed spans and anchors in action-step units, with query coordinates assigned from the action schedule. The comparison evaluates the complete coordinate design, including its scale and active temporal subspaces.

\paragraph{EarlyQ and bidirectional construction.}
EarlyQ reverses the feature roles to $\operatorname{Attn}(Q_a,K_b,V_b)$ and uses a negative span with the earlier endpoint as anchor. LateQ follows the native pair mask. EarlyQ allows reversed relation edges beyond that mask while leaving native attention unchanged. The direction labels therefore identify joint content/address/visibility configurations. The bidirectional variant builds both banks, shares the relation K/V projections and key normalization, and reads the two banks with separate softmax normalization and per-head gates before combining their updates. It contains 588 relation tokens and approximately twice the branch computation. Both implementations add 566.51M parameters to two decimal places.

\paragraph{Evaluation and aggregation.}
LIBERO evaluates 40 tasks with 50 episodes per task for each training seed, or 2,000 episodes per seed. Main-paper Table~\ref{tab:fast_ablation} reports the mean and sample variance across three training seeds. Sample variance is reported in squared percentage points.

\subsection{Training-Trajectory Evaluation}
\label{app:fast_training}
Figure~\ref{fig:fast_training} and Table~\ref{tab:fast_training}
compare Native, LateQ, and EarlyQ at matching checkpoints for one
training seed. Both RMA configurations use \delrope{}. EarlyQ reaches
98.50\% in this trajectory. Table~\ref{tab:main} reports the best EarlyQ
run at 99.05\%.

Both RMA configurations trail Native at 2K and lead at 4K, 6K,
and 8K. The gap is largest at 8K, when Native's success rate dips.
From 16K onward, all differences are within 0.50 percentage points.

\begin{appendixfigure}
\centering
\includegraphics[width=0.46\linewidth]{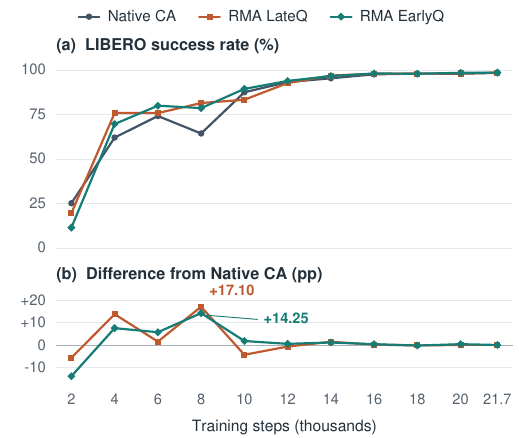}
\caption{\textbf{FastWAM training trajectories on LIBERO.}
(a) Success rates. (b) Success-rate differences from native cross attention.
Each point uses 40 tasks with 50 episodes each, for one training seed.
Lines join the measured checkpoints directly.}
\label{fig:fast_training}
\end{appendixfigure}

\begin{appendixtable}
\centering\small
\setlength{\tabcolsep}{6pt}
\caption{FastWAM training-trajectory success rates (\%). Each entry summarizes 2,000 episodes across 40 tasks.}
\label{tab:fast_training}
\begin{tabular}{rrrr}
\toprule
Steps (K) & Native CA & RMA LateQ & RMA EarlyQ\\
\midrule
2 & 25.10 & 19.55 & 11.40\\
4 & 62.00 & 75.80 & 69.60\\
6 & 74.10 & 75.75 & 79.90\\
8 & 64.30 & 81.40 & 78.55\\
10 & 87.45 & 83.25 & 89.35\\
12 & 93.15 & 92.60 & 93.80\\
14 & 95.30 & 96.85 & 96.55\\
16 & 97.50 & 97.80 & 98.00\\
18 & 97.95 & 97.90 & 97.85\\
20 & 97.85 & 98.00 & 98.35\\
21.7 & 98.35 & 98.50 & 98.50\\
\bottomrule
\end{tabular}
\end{appendixtable}

\section{MMAudio Metrics and Relation Sets}
\label{app:mmaudio}
Native retains MMAudio's aligned RoPE.
All configurations in Table~\ref{tab:mmaudio_raw} use the small-16k
model, the same VGGSound training data and initialization, and the same
training schedule for 300K updates. Evaluation uses the final EMA
weights and the same 15,221 clips. Configurations generate eight-second,
16\,kHz audio under matched sampling and conditioning.
DeSync uses the synchronization evaluation of
Synchformer~\cite{iashin2024synchformer}, and IB-Score measures
ImageBind correspondence~\cite{girdhar2023imagebind}. Audio distribution
and semantic metrics use PANNs and PaSST features
\cite{kong2020panns,koutini2022passt}, following the MMAudio protocol.
Figure~\ref{fig:mmaudio} reports relative changes from Native, with
signs aligned so that positive values indicate improvement.
The Mean in Fig.~\ref{fig:mmaudio} is an equally weighted summary of the nine
percentage changes. The three
individual metrics, FD-VGG, FD-PASST, and DeSync, were selected by the
magnitude of Main5 improvement. Table~\ref{tab:mmaudio_raw} reports all nine metrics.

The lag sets are Adjacent1 $\{1\}$, Short3 $\{1,2,4\}$,
Main5 $\{1,2,4,8,16\}$, and Wide8
$\{1,2,4,8,16,24,32,48\}$. They yield 63/185/289/377 pairs and
441/1,295/2,023/2,639 relation tokens. All four relation configurations
add 233,244 parameters; relation count and readout computation vary.

\begin{appendixtable}
\centering\scriptsize
\setlength{\tabcolsep}{3.5pt}
\caption{\textbf{Complete MMAudio metrics for the main result, relation sets, and endpoints.}}
\label{tab:mmaudio_raw}
\begin{tabular}{lrrrrrrrrr}
\toprule
Configuration & DeSync & IB & FD-VGG & FD-PANN & FD-PASST & KL-PANN & KL-PASST & ISC-PANN & ISC-PASST \\
 & $\downarrow$ & $\uparrow$ & $\downarrow$ & $\downarrow$ & $\downarrow$ & $\downarrow$ & $\downarrow$ & $\uparrow$ & $\uparrow$ \\
\midrule
Native & 0.6306 & 0.25966 & 0.9507 & 6.88838 & 65.33268 & 1.75317 & 1.64438 & 9.85974 & 8.90357 \\
Adjacent1 & 0.6360 & 0.25776 & 0.9711 & 7.06686 & 66.15475 & 1.76046 & 1.65659 & 9.70119 & 8.75234 \\
Short3 & 0.6260 & 0.25862 & 0.9954 & 6.94524 & 65.78932 & 1.75062 & 1.64958 & 9.78999 & 8.81177 \\
Main5 (LateQ) & 0.6230 & 0.26005 & 0.9248 & 6.82119 & 64.51388 & 1.75146 & 1.64301 & 9.88691 & 8.92392 \\
Wide8 & 0.6239 & 0.25953 & 0.9491 & 6.85197 & 65.72386 & 1.77169 & 1.66286 & 9.79415 & 8.91696 \\
Main5 (EarlyQ) & 0.6276 & 0.25926 & 0.9230 & 6.94593 & 64.82650 & 1.75317 & 1.64479 & 9.78867 & 8.96601 \\
\bottomrule
\end{tabular}

\end{appendixtable}

The Main5 endpoint comparison fixes the relation set and Stage~2
temporal addresses while changing the Stage~1
query and key/value direction. The relation-set comparisons vary
temporal pairings, relation counts, and readout computation at fixed
parameter count.

\section{ME-Dex Evaluation and Relation Pathway}
\label{app:medex_coverage}
All five configurations use the full-joint visual/tactile/action model,
a shared training seed, and 50K updates. The tactile expert starts from
random initialization and is jointly trained; the tactile autoencoder
is pretrained and frozen. The Native reference includes the tactile
expert.

\paragraph{Full evaluation.}
All five configurations complete the same 10,000 cases with live tactile
feedback, covering 50 tasks and 5,000 cases in each of the Clean and
Random domains. Initial conditions, instructions, and noise are matched
across configurations. Table~\ref{tab:medex} reports the two domain success rates
and their equal-weight mean. Table~\ref{tab:main} and Fig.~\ref{fig:overview} use the same evaluation.

\paragraph{Relation pathway.}
The bridge uses tactile-relation queries to read visual-relation
keys/values and adds the result to the layer-local tactile relations.
Action queries then read the original visual and updated tactile
relations in the same layer. The endpoint comparison changes both
relation content and signed time addresses.
\section{Computational Cost}
\label{app:cost}
\paragraph{Runtime.}
Table~\ref{tab:cost} compares Native and RMA in steady-state execution,
using matched backbone weights, inputs, precision, batch size, and step
counts. Timing starts with prepared inputs.

FastWAM uses trained weights and ten sampling steps, including VAE
encoding and action return. MMAudio inference uses 25 sampling steps,
including VAE and vocoder processing. The MMAudio training workload
times an EarlyQ training update at batch size 16, including the parameter
update. FlowWAM uses an initialized sampler with 25 video and 50 action
steps. ME-Dex uses initialized bridge samplers with synthetic inputs and
ten denoising steps.

\begin{appendixtable}
\centering\scriptsize
\setlength{\tabcolsep}{4pt}
\caption{\textbf{Runtime by workload.} Times are milliseconds per sampler
call or training update. RMA overhead is the paired percentage increase
over Native. We take medians over windows within each run, then across
three runs.}
\label{tab:cost}
\begin{tabular}{lrrr}
\toprule
Workload & Native & RMA & Overhead (\%)\\
\midrule
FastWAM LateQ & 267.58 & 325.87 & 21.76\\
FastWAM EarlyQ & 267.85 & 326.33 & 21.85\\
FlowWAM (initialized) & 1494.22 & 1716.86 & 14.86\\
MMAudio inference & 342.32 & 381.72 & 11.47\\
MMAudio training (B16) & 53.93 & 74.16 & 37.51\\
ME-Dex LateQ bridge (init.) & 368.42 & 838.53 & 127.63\\
ME-Dex EarlyQ bridge (init.) & 368.56 & 839.24 & 127.69\\
\bottomrule
\end{tabular}
\end{appendixtable}

\paragraph{Parameter counts.}
Table~\ref{tab:cost_parameters} reports registered model parameters.
ME-Dex counts cover the joint denoiser.

\begin{appendixtable}
\centering\scriptsize
\setlength{\tabcolsep}{3pt}
\caption{\textbf{Registered model parameters.} Counts are in millions.}
\label{tab:cost_parameters}
\begin{tabular}{lrrrr}
\toprule
Model & Native & RMA & Added & Increase\\
\midrule
FastWAM & 6725.399 & 7291.908 & 566.508 & 8.42\%\\
FlowWAM & 5779.105 & 6534.450 & 755.345 & 13.07\%\\
MMAudio & 157.284 & 157.517 & 0.233 & 0.15\%\\
ME-Dex direct & 6279.408 & 6869.698 & 590.289 & 9.40\%\\
ME-Dex full bridge & 6279.408 & 6894.274 & 614.865 & 9.79\%\\
\bottomrule
\end{tabular}
\end{appendixtable}

\section{Contextual References in Figure~\ref{fig:overview}}
\label{app:figure_context}
The connected curves in Fig.~\ref{fig:overview} use the main comparisons
in Table~\ref{tab:main}. The isolated markers provide published context (Table~\ref{tab:figure_context}).
These points retain the protocols of the cited reports. The MMAudio
diamonds additionally identify results from different evaluation
conditions. The success and FD-VGG axes allocate the outer 65\% of the radius to
the marked comparison windows and compress weaker values into the inner
35\%. Pose2Motion uses reversed linear RMSE scales. The plot retains all
points and presents comparisons axis by axis.

\begin{appendixtable}
\centering\small
\setlength{\tabcolsep}{5pt}
\caption{\textbf{Published context shown in Figure~\ref{fig:overview}.}
Robot scores are success percentages; audio scores are FD-VGG.}
\label{tab:figure_context}
\begin{tabular}{llll}
\toprule
Axis / benchmark & Contextual method & Value & Reporting source\\
\midrule
FastWAM / RoboTwin 2.0 & Motus & 87.84 & FastWAM, Table 1~\cite{yuan2026fastwam}\\
 & $\pi_{0.5}$ & 79.80 & FastWAM, Table 1~\cite{yuan2026fastwam}\\
FastWAM / LIBERO & $\pi_{0.5}$ & 96.90 & FastWAM, Table 2~\cite{yuan2026fastwam}\\
 & LingBot-VA & 98.50 & FastWAM, Table 2~\cite{yuan2026fastwam}\\
FastWAM / LIBERO-Plus & 4D-WAM & 71.01 & 4D-WAM, Table 2~\cite{yang2026fourDwam}\\
 & OpenVLA-OFT & 69.60 & LIBERO-Plus official benchmark~\cite{fei2025liberoplus}\\
FlowWAM / RoboTwin 2.0 & Motus & 87.84 & FlowWAM, Table 1~\cite{chen2026flowwam}\\
 & $\pi_{0.5}$ & 43.41 & FlowWAM, Table 1~\cite{chen2026flowwam}\\
MMAudio / VGGSound & FoleyCrafter & 2.51 & MMAudio, Table 1~\cite{cheng2025mmaudio}\\
 & V2A-Mapper & 0.84 & MMAudio, Table 1~\cite{cheng2025mmaudio}\\
\bottomrule
\end{tabular}
\end{appendixtable}

The RoboTwin reference values are domain means. OpenVLA-OFT uses
the official LIBERO-Plus task-weighted zero-shot aggregate. In the
MMAudio report, V2A-Mapper uses samples generated with video-only conditioning.
\section{Physical Signals and Temporal Modeling Context}
\label{app:physical_context}
Low-dimensional, high-frequency physical signals raise architectural
questions about where they enter a multimodal computation and how they
influence a receiving task. Tactile-VLA places tactile history in the
context of a pretrained vision--language model, while TacFiLM uses
tactile information to modulate visual processing
\cite{huang2025tactilevla,morissette2026tacfilm}.
DECO studies modality-specific conditioning paths, and T-Rex separates
high-frequency tactile refinement from slower visual--language processing
\cite{li2026deco,niu2026trex}.
FTP-1 and SimpleTouch retain tactile experts, while VT-WAM and
Tactile-WAM study how tactile and visual streams read one another
\cite{yuan2026ftp1,yang2026simpletouch,tian2026vtwam,wu2026tactilewam}.
ME-Dex illustrates RMA's corresponding design choice: its tactile
relations read visual relations before contributing to action prediction
(Appendix~\ref{app:medex_coverage}).

Physical observation time also differs from the time variable used to
generate a sample. Diffusion samplers and probability-flow formulations
describe progression through a generative process
\cite{song2021ddim,song2021scoresde}.
Neural ODEs, latent ODEs, and neural controlled differential equations
model evolution or irregular observations along a data timeline
\cite{chen2018neuralode,rubanova2019latentode,kidger2020neuralcde}.
StreamingFlow applies continuous-time evolution to asynchronous
multimodal streams~\cite{shi2024streamingflow}.
\delrope{} addresses a related interface question: how the physical
support of an already constructed relation enters attention matching.
This operation is compatible with a model's generative-time conditioning
and its representation of dynamics.
\section{Relation Computation as an Architectural Interface}
\label{app:scope}
RMA separates three design questions: what relations participating
modalities construct, how those relations enter cross-modal interaction,
and how native and relational information form a receiving representation.
A relation token has constructed content and an address used for
matching. The receiving query determines how it is read. This separation
allows relation construction, token encoding, and interaction paths to
be designed together within the same framework.

\paragraph{A hypothesis motivated by orders of world state.}
For a sufficiently smooth physical state $x(t)$, local dynamics relate
observations through
\begin{equation}
x(t+h)=x(t)+h\dot{x}(t)+\tfrac12h^2\ddot{x}(t)+O(h^3).
\end{equation}
Position observations, motion rates, and contact responses emphasize
different aspects of physical change. The expansion motivates examining
whether learned relations can make such information easier to use across
modalities, and whether their temporal support helps organize that use.
The nuScenes controls evaluate how physical-time coordinates organize
constructed representations.
\section{Relation Construction and Compositional Attention}
\label{app:composition_context}
Composing attention operations is an established architectural approach.
MCAN combines self-attention and guided attention, while MBT restricts
cross-modal communication through shared bottleneck
tokens~\cite{yu2019mcan,nagrani2021mbt}. Perceiver separates input reading
from latent processing, and Perceiver IO adds queries for structured
output decoding~\cite{jaegle2021perceiver,jaegle2022perceiverio}.
Set Transformer combines induced attention and attention-based pooling
for set inputs~\cite{lee2019settransformer}.

Explicit relation computation supplies a complementary design axis.
Relation Networks aggregate learned functions of object pairs, while
Interaction Networks distinguish relational effects from object
updates~\cite{santoro2017relations,battaglia2016interaction}.
Graph networks make the representation passed between blocks explicit,
allowing blocks to be composed~\cite{battaglia2018graphnetworks}.
BAN and X-Linear enrich cross-modal computations with bilinear
interactions~\cite{kim2018ban,pan2020xlinear}. Abstractors disentangle
relational representations from object features; DAT processes relational
and sensory information through distinct attention
heads~\cite{altabaa2024abstractors,altabaa2024dat}.
Both Abstractors and DAT discuss compositions of relational computations.
RMA builds on this broader research direction by constructing
pair-conditioned, content-carrying relations within participating
modalities and exposing them to subsequent cross-modal readout.

\begin{appendixtable}
\centering\small
\setlength{\tabcolsep}{5pt}
\caption{\textbf{Architectural choices relevant to relation-mediated transfer.}
Representative architectures differ in the intermediate representations
they construct and the computational roles assigned to them.}
\label{tab:composition_context}
\begin{tabular}{p{0.25\textwidth}p{0.32\textwidth}p{0.35\textwidth}}
\toprule
Approach & Representation used for interaction & Organization of subsequent computation\\
\midrule
MCAN / MBT~\cite{yu2019mcan,nagrani2021mbt} & Modality features / shared bottleneck tokens & Compose within- and cross-modal attention or constrain communication through a bottleneck.\\
Perceiver / Perceiver IO~\cite{jaegle2021perceiver,jaegle2022perceiverio} & Latents populated by input-dependent attention & Separate input reading, latent processing, and output querying.\\
BAN / X-Linear~\cite{kim2018ban,pan2020xlinear} & Bilinear feature interactions & Enrich attention-based aggregation and combine blocks or attention maps.\\
Abstractors / DAT~\cite{altabaa2024abstractors,altabaa2024dat} & Explicit relational representations & Separate relational processing from sensory features; support further relational computation.\\
RMA & Pair-conditioned content with an assigned matching address & Construct relations, query or update them across modalities, and integrate their readout with native information.\\
\bottomrule
\end{tabular}
\end{appendixtable}

\paragraph{What is composed in RMA?}
FlowWAM shares one relation bank across flow and action queries.
The ME-Dex bridge updates a tactile relation bank with visual relations
before joint readout. Both compose cross-modal operations over
constructed relations.

\paragraph{Reasoning programs and non-local attention.}
Neural Module Networks assemble learned operations according to question
structure~\cite{andreas2016nmn}. Non-local blocks aggregate features across
distant positions~\cite{wang2018nonlocal}. In these experiments, RMA uses
specified relation sets and connection patterns to construct
representations for later queries.

\paragraph{Temporal instances and pretrained representations.}
TRN models relations among sampled frames, and TRX matches ordered
frame tuples across query and support videos~\cite{zhou2018trn,perrett2021trx}.
These precedents support studying constructed temporal representations.
RMA uses temporal pairing as one instance and \delrope{} to organize its
cross-modal readout. Connecting pretrained representations to a new receiver is
also an established objective in Flamingo and
BLIP-2~\cite{alayrac2022flamingo,li2023blip2}. 

\section{Action-Conditioned Reading of Visual Relations}
\label{app:action_readout}
\paragraph{Diagnostic setting.}
We analyze the final denoising step of FastWAM on five LIBERO clips.
The 32 action queries read relations for latent pairs $(0,1)$,
$(1,2)$, and $(0,2)$, using the temporal addresses in
Appendix~\ref{app:vae_time}.

\paragraph{Aggregation.}
We sum the normalized attention probabilities over the 98 keys in each
relation group. For the primary analysis,
each layer/head receives a weight proportional to its gated-output RMS,
averaged over all 32 action positions. These weights remain fixed across
positions within each clip, and clips are averaged equally.
Figure~\ref{fig:action_readout} subtracts each group's own mean over
positions 1--8, so its vertical axis measures changes in attention share.
Table~\ref{tab:action_readout} reports absolute shares and an equal-head
analysis.

\begin{appendixtable}
\centering\small
\setlength{\tabcolsep}{4pt}
\caption{\textbf{Absolute relation-attention shares.}
Early and late denote action positions 1--8 and 25--32. Shares are
percentages; differences are percentage points. Later-ending sums
$(1,2)$ and $(0,2)$.}
\label{tab:action_readout}
\begin{tabular}{llrrr}
\toprule
Aggregation & Pair & Early & Late & Difference\\
\midrule
Activity weighted & $(0,1)$ & 50.95 & 38.71 & $-12.24$\\
 & $(1,2)$ & 15.58 & 22.51 & $+6.93$\\
 & $(0,2)$ & 33.47 & 38.78 & $+5.31$\\
 & Later-ending & 49.05 & 61.29 & $+12.24$\\
\midrule
Equal head & $(0,1)$ & 41.09 & 36.92 & $-4.17$\\
 & $(1,2)$ & 26.41 & 29.88 & $+3.47$\\
 & $(0,2)$ & 32.51 & 33.20 & $+0.69$\\
 & Later-ending & 58.91 & 63.08 & $+4.17$\\
\bottomrule
\end{tabular}
\end{appendixtable}

\paragraph{Readout pattern.}
Under both aggregation schemes, all five clips show reduced attention
to $(0,1)$ and increased attention to $(1,2)$ and $(0,2)$ between the
early and late action windows. The groups vary in both content and
temporal address. Table~\ref{tab:fast_ablation} evaluates \delrope{} with relation construction
held fixed.

\section*{LLM Usage Statement}
We used OpenAI Codex to draft and revise portions of the manuscript, assist
with figure and table preparation, and check the LaTeX layout and compilation.

We also used OpenAI Codex to adapt the supplementary code for review and
prepare the code archives and their run instructions.

\end{document}